\documentclass[10pt,twocolumn,letterpaper]{article}

\usepackage[dvipsnames]{xcolor}

\usepackage{cvpr}              %

\makeatletter
\@namedef{ver@everyshi.sty}{}
\makeatother
\usepackage{tikz}

\usepackage[accsupp]{axessibility}

\usepackage[T1]{fontenc}
\usepackage[utf8]{inputenc}
\usepackage{algorithm} %
\usepackage{algpseudocode}
\usepackage{csvsimple} %
\usepackage{amsfonts,dcolumn}
\usepackage{array}
\usepackage{gensymb}
\usepackage{amsmath} %
\usepackage{adjustbox}
\usepackage{booktabs} %
\usepackage{graphicx}
\usepackage{standalone} %
\usepackage{makecell}
\usepackage{subcaption}

\usepackage{tikz}
\usetikzlibrary{fadings}

\newcommand{\nbf}{\mathbf{n}}
\newcommand{\obf}{\mathbf{o}}
\newcommand{\pbf}{\mathbf{p}}
\newcommand{\tbf}{\mathbf{t}}
\newcommand{\vbf}{\mathbf{v}}

\newcommand{\xbf}{\mathbf{x}}
\newcommand{\kbf}{\mathbf{k}}

\newcommand{\cross}{\times}
\newcommand{\norm}[1]{\left\lVert#1\right\rVert}

\newcommand{\korm}{\boldsymbol{k}_\text{orm}}

\newcommand{\kd}{\boldsymbol{k}_\text{d}}
\newcommand{\dbf}{\boldsymbol{d}}

\usepackage{mathtools}

\newcommand{\dotprod}[2]{\left< #1,#2 \right>}
\newcommand{\stopgrad}[1]{\text{sg}\left[#1\right]}
\newcommand{\sign}[1]{\text{sign}(#1)}
\renewcommand{\angle}{\measuredangle}

\DeclareMathOperator*{\argmin}{arg\,min}

\definecolor{cvprblue}{rgb}{0.21,0.49,0.74}
\usepackage[pagebackref,breaklinks,colorlinks,citecolor=cvprblue]{hyperref}

\def\paperID{14557} %
\def\confName{CVPR}
\def\confYear{2024}

\title{QUADify: Extracting Meshes with Pixel-level Details and Materials from Images}

\newcommand*{\affaddr}[1]{#1}
\newcommand*{\affmark}[1][*]{\textsuperscript{#1}}
\newcommand*{\email}[1]{\texttt{\small#1}}
\newcommand*{\spacer}{\hspace{0.25cm}}
\author{
    Maximilian Fr\"uhauf\affmark[1,2]
    \spacer
    Hayko Riemenschneider\affmark[2]
    \spacer
    Markus Gross\affmark[1,2]
    \spacer
    Christopher Schroers\affmark[2]
    \\
    \affaddr{\affmark[1]ETH Z\"urich}
    \spacer\spacer
    \affaddr{\affmark[2]DisneyResearch|Studios}
    \\
    \email{\{max.fruehauf, hayko, gross, christopher.schroers\}@disneyresearch.com}
}

\begin{document}
\maketitle

\begin{abstract}
Despite exciting progress in automatic 3D reconstruction from images, excessive and irregular triangular faces in the resulting meshes still constitute a significant challenge when it comes to adoption in practical artist workflows. Therefore, we propose a method to extract regular quad-dominant meshes from posed images. More specifically, we generate a high-quality 3D model through decomposition into an easily editable quad-dominant mesh with pixel-level details such as displacement, materials, and lighting. To enable end-to-end learning of shape and quad topology, we QUADify a neural implicit representation using our novel differentiable re-meshing objective. Distinct from previous work, our method exploits artifact-free Catmull-Clark subdivision combined with vertex displacement to extract pixel-level details linked to the base geometry. Finally, we apply differentiable rendering techniques for material and lighting decomposition to optimize for image reconstruction. Our experiments show the benefits of end-to-end re-meshing and that our method yields state-of-the-art geometric accuracy while providing lightweight meshes with displacements and textures that are directly compatible with professional renderers and game engines.

\end{abstract}

\section{Introduction}\label{sec:intro}

Creating 3D content for entertainment platforms is both time-consuming and entails technical and artistic skills.
Industry and academia have recently been working on automatic 3D content creation to reduce production costs and allow artists to prioritize creativity.
Photogrammetry~\cite{snavelyPhotoTourismExploring2006, pollefeysImages3DModels2002}, is a classical solution for converting multiple images of a real-world object into a 3D model.
This multi-step process typically consists of stages such as multi-view stereo, feature extraction \& matching, geometric extraction, texture parametrization, material baking, and de-lighting~\cite{schonbergerPixelwiseViewSelection2016,schonbergerStructurefromMotionRevisited2016}.
Each stage has conflicting optimization objectives, introducing cumulative errors.
As a result, artists spend a significant amount of time manually cleaning up these 3D scans for production use.

\begin{figure}
  \centering
  \adjustbox{width=\linewidth, trim={15pt 0pt 8pt 0pt}, clip}{

\newcommand{\nerfroot}{data/titlefigure}
\newcommand{\nvdiffrecroot}{data/nerf_synthetic_nvdiffrec}

\newcommand\igchair[1][]{\includegraphics[width=3.3cm, trim ={6cm 1.2cm 6.5cm 3cm}, clip, #1]}
\newcommand\igcrop[1][]{\includegraphics[height=1.5cm, trim ={13cm 6cm 10cm 18cm}, clip, #1]}

{
\setlength\tabcolsep{1pt}
\begin{tabular}{ccccccc}
    \multicolumn{2}{c}{\igchair{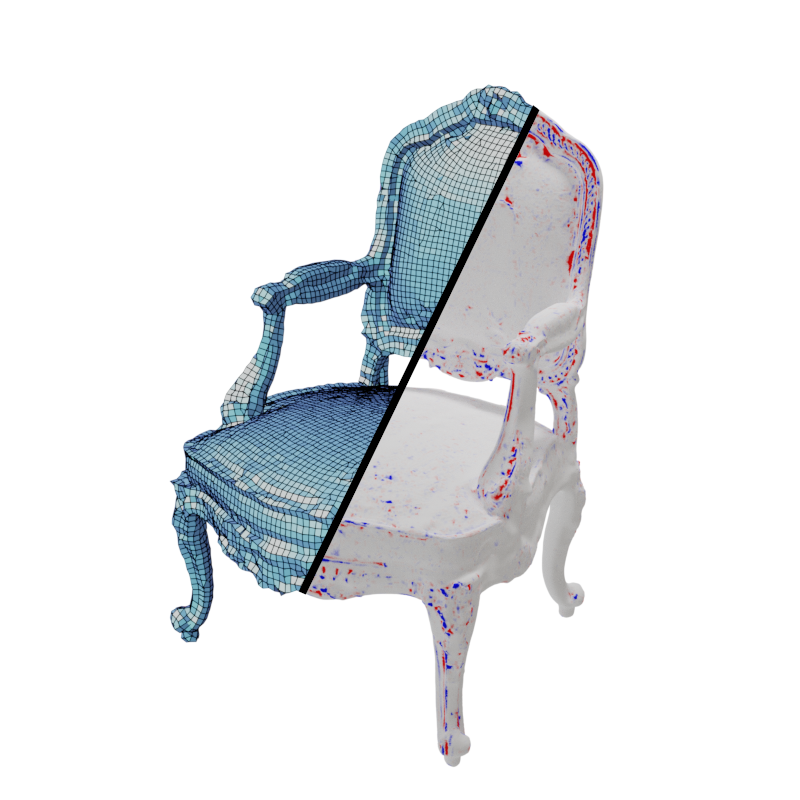}} &
    \multicolumn{2}{c}{\igchair{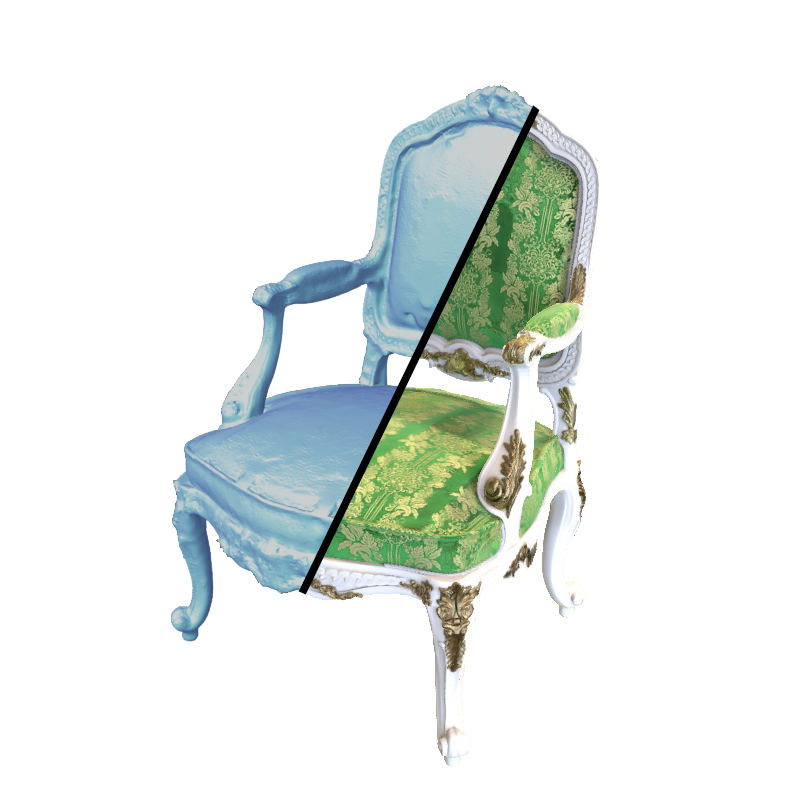}}   &
    \multicolumn{2}{c}{\igchair{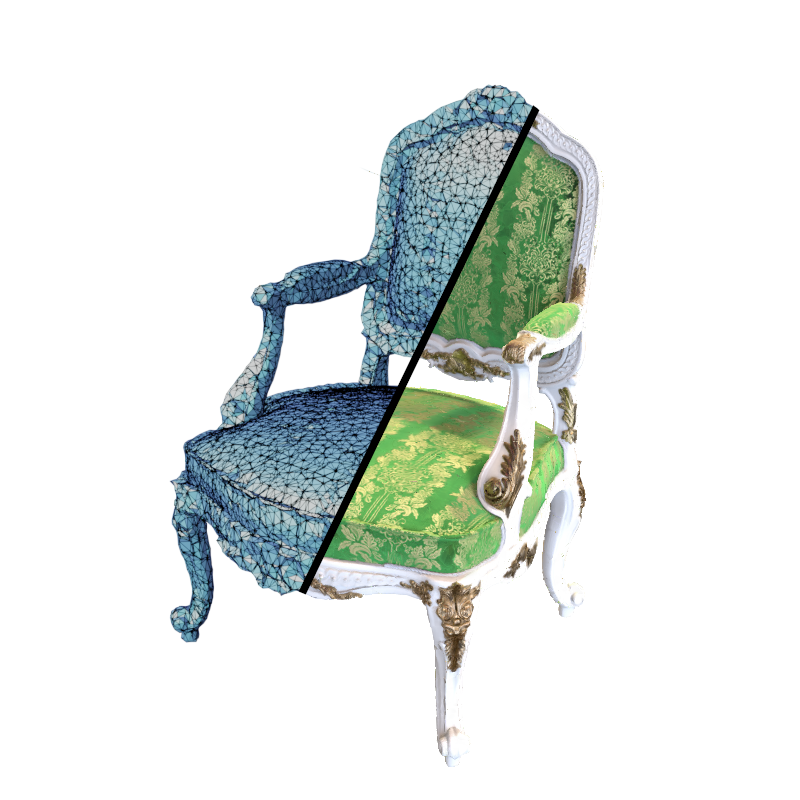}}
    \\
    \igcrop{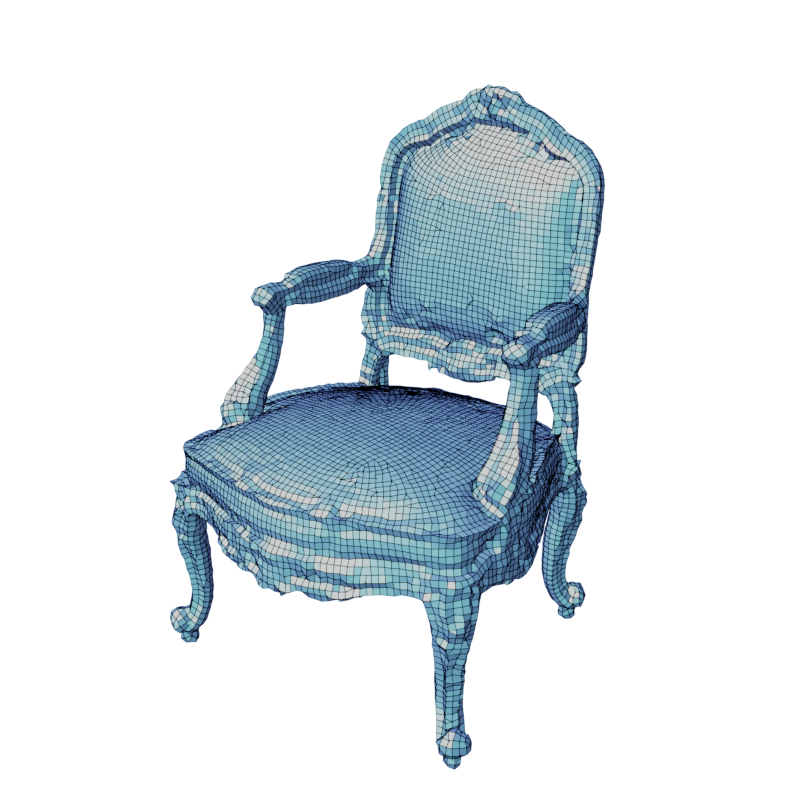}              & \igcrop{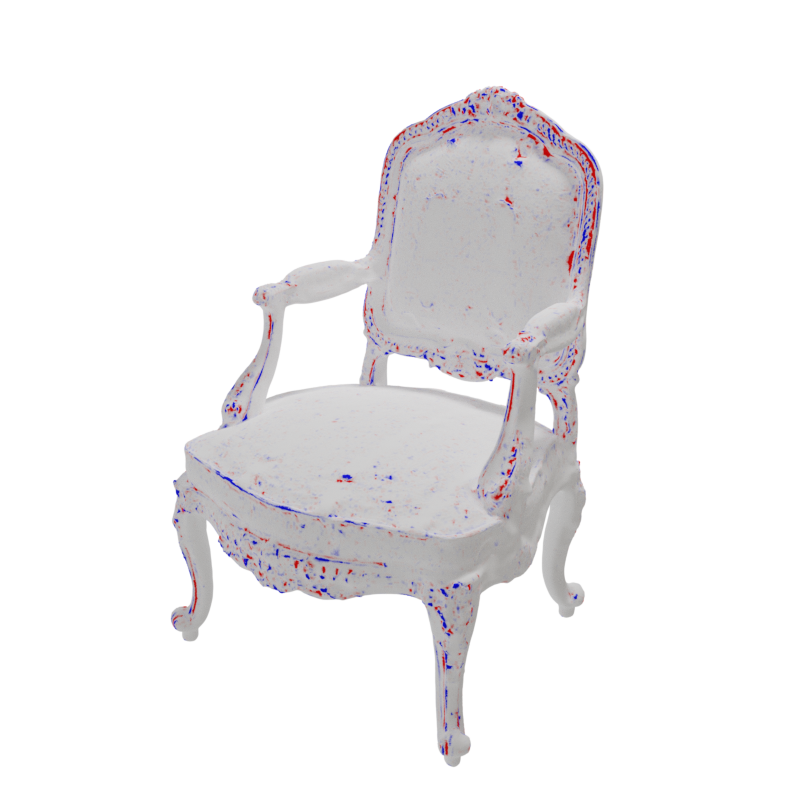}   &
    \igcrop{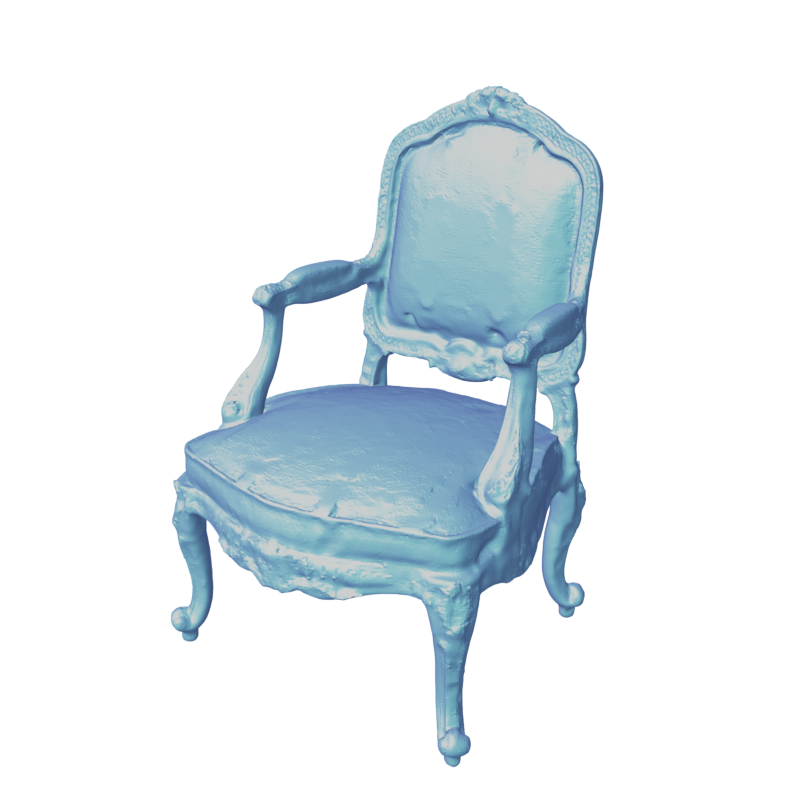}                   & \igcrop{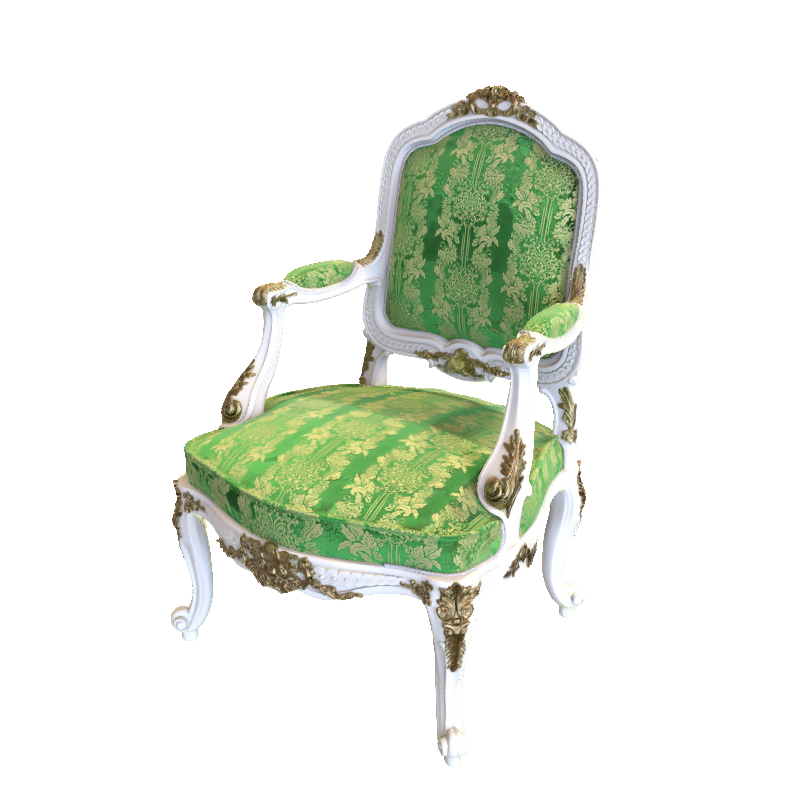} &
    \igcrop{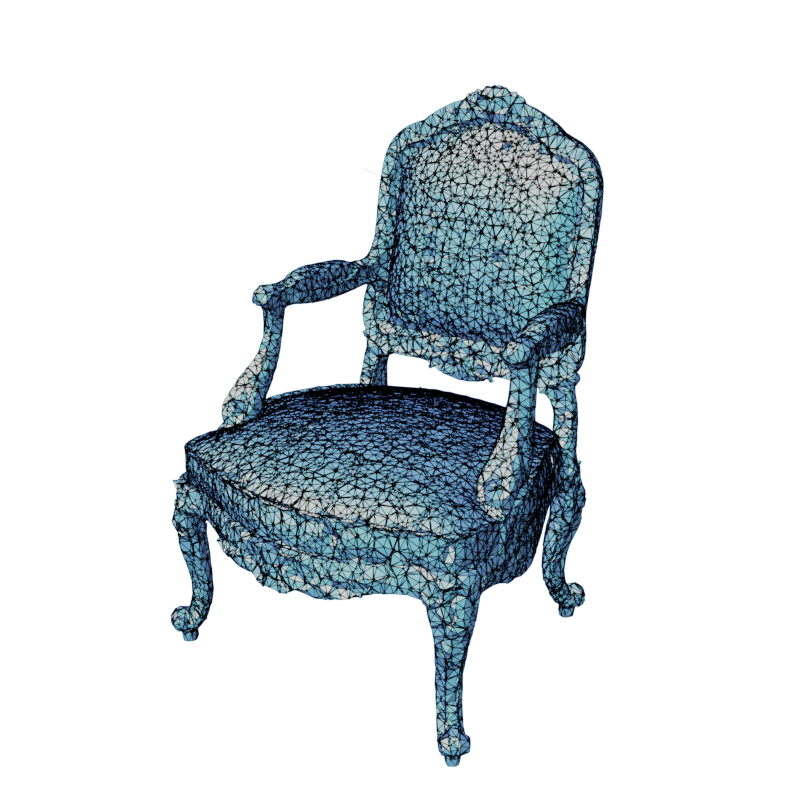}              & \igcrop{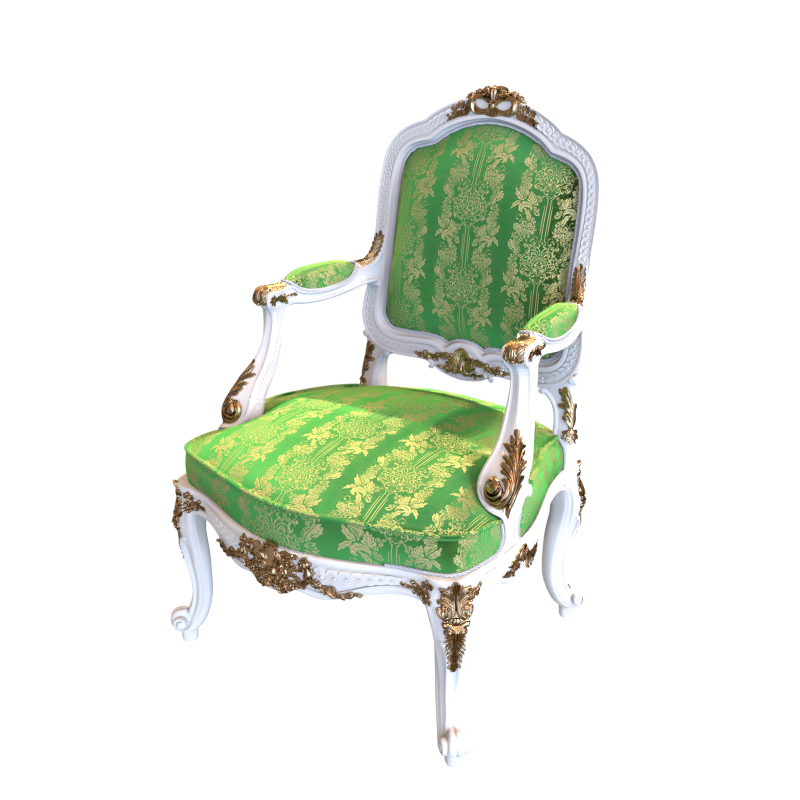}      &
    \\
    \multicolumn{2}{c}{ \makecell{Our editable mesh                                                                       \& \\ subdiv. displacement} } &
    \multicolumn{2}{c}{ \makecell{Our fine details                                                            \&             \\ decomposed materials} } &
       \multicolumn{2}{c}{Nvdiffrec~\cite{munkbergExtractingTriangular3D2022}}
    \\
\end{tabular}
}

}
  \caption{
    Our end-to-end learning uses re-meshing, subdivision, and displacement to produce a regular quad-dominant mesh, which is aligned to the surface features with pixel-level details.}
  \label{fig:title-figure}
\end{figure}

In this work, we frame the task as an \textit{inverse rendering} problem and end-to-end optimize for the surface, material, and lighting parameters which best reconstruct the captured images.
While recent differentiable rendering approaches can effectively reconstruct objects, they combine geometry, material, and lighting into one neural network~\cite{mildenhallNeRFRepresentingScenes2020a, wangNeuSLearningNeural2021, liNeuralangeloHighFidelityNeural2023}.
Disentangling these surface parameters has been proposed on implicit surfaces~\cite{zhangNeRFactorNeuralFactorization2021, bossNeRDNeuralReflectance2021a, bossNeuralPILNeuralPreIntegrated2021}, but surface extraction usually relies on iso-surfacing techniques like Marching Cubes (MC)~\cite{nielsonMarchingCubes2003,lorensenMarchingCubesHigh1987}, resulting in geometric inconsistencies, particularly at coarser resolutions.
Working directly on triangles meshes~\cite{hasselgrenShapeLightMaterial2022, munkbergExtractingTriangular3D2022} is promising, but these meshes can contain "sliver" triangles, which create artifacts if the mesh deforms during animation and simulation.

Quad re-meshing aims to extract superior meshes by optimizing for regular topology aligned to a triangle mesh~\cite{bommesMixedIntegerQuadrangulation2009, jakobInstantFieldalignedMeshes2015,huangQuadriFlowScalableRobust2018}.
However, this can introduce inaccuracies when approximating the input mesh based on surface heuristics alone.
Importantly, these quad meshes can be subdivided without introducing artifacts using Catmull-Clark subdivision~\cite{catmullRecursivelyGeneratedBspline1978,dupuyHalfedgeRefinementRule2021} and offer advantages in texturing and mesh editing.
Existing techniques are however non-differentiable, preventing the correction of re-meshing errors by tweaking the input surface.

We present a novel method to directly extract quad-dominant meshes with decomposed materials and lighting from multi-view images of objects.
We assume the object is lit under a single unknown environment with corresponding camera poses and foreground masks.
Our approach extracts quad meshes by iteratively optimizing an orientation and position field, commonly used in re-meshing~\cite{jakobInstantFieldalignedMeshes2015,bommesMixedIntegerQuadrangulation2009,schertlerFieldalignedOnlineSurface2017}, while fitting the object's shape with a Signed Distance Function (SDF).
We introduce a differentiable formulation of re-meshing a triangle mesh extracted from the SDF to a quad-dominant mesh by jointly learning orientation and position fields while reconstructing the surface.
Further, we apply a differentiable version of Catmull-Clark subdivision and pixel-level displacement to recover details smaller than individual quad faces.
Building on Nvdiffrec~\cite{munkbergExtractingTriangular3D2022}, we extract spatially-varying materials and environment lighting, producing high-quality meshes directly compatible with current production pipelines.
We optimize the surface, orientation and position fields, material, and lighting parameters end-to-end and achieve competitive results in view interpolation and state-of-the-art surface accuracy with significantly improved topology driven mainly by an image loss.
Our contributions include:
\begin{itemize}
  \item An end-to-end differentiable reconstruction of images to quad-dominant meshes. We represent large-scale shapes as the surface mesh and high-frequency details as displacement and material roughness.
  \item A novel self-learning of orientation and position fields, enabling stable re-meshing and gradient propagation.
  \item An unprecedented level of mesh details through pixel-level displacement of the quad mesh using differentiable Catmull-Clark subdivision.
\end{itemize}

\section{Related Work}

\paragraph{Classical methods}
for Multi-View 3D reconstruction traditionally find image correspondences to estimate depth maps or combine shapes in a voxel grid.
For depth-based methods, a point cloud is reconstructed by identifying correspondences between images, limited by the difficulty of finding accurate point matches~\cite{schonbergerPixelwiseViewSelection2016}.
Voxel-based methods, on the other hand, optimize over a voxel grid by enforcing photometric multi-view consistency~\cite{broadhurstProbabilisticFrameworkSpace2001}, but are limited by the cubic memory requirement with increasing resolution.

\paragraph{Neural implicit methods}
have recently gained in popularity for novel view synthesis~\cite{mildenhallNeRFRepresentingScenes2020a,mullerInstantNeuralGraphics2022} and reconstruction~\cite{wangNeuSLearningNeural2021, liNeuralangeloHighFidelityNeural2023} tasks.
NeRF~\cite{mildenhallNeRFRepresentingScenes2020a} learns a volumetric density field similar to the voxel-based approach described above but fails to extract high-quality surfaces due to a lack of surface constraints.
NeuS~\cite{wangNeuSLearningNeural2021,wangNeuS2FastLearning2022} and Neuralangelo~\cite{liNeuralangeloHighFidelityNeural2023}, instead learn a Signed Distance Field (SDF), enabling high-quality surface reconstructions but cannot be used directly in traditional rendering pipelines, which require an explicit mesh.
Even though a mesh can be extracted at inference time, this introduces additional errors not accounted for in the optimization~\cite{shenDeepMarchingTetrahedra2021}, resulting in either excessive geometry to represent the scene or limited accuracy at low resolutions.

\paragraph{Explicit methods}
commonly extract a 3D mesh from images by
optimizing a reconstruction loss on a fixed mesh topology~\cite{chenLearningPredict3D2019,luanUnifiedShapeSVBRDF2021,worchelMultiViewMeshReconstruction2022,walkerExplicitNeuralSurfaces2023}.
Recent work explores differentiable meshing of an implicit field
~\cite{shenDeepMarchingTetrahedra2021,shenFlexibleIsosurfaceExtraction2023,liaoDeepMarchingCubes2018,chenNeuralDualContouring2022, chenNeuralMarchingCubes2021}, allowing for changing topology during optimization.
Even though extracting an explicit mesh from an SDF is generally not globally continuous, in practice, local discontinuities do not obstruct the optimization when using modern momentum-based optimizers~\cite{kingmaAdamMethodStochastic2017, shenDeepMarchingTetrahedra2021}.
In particular, Nvdiffrec~\cite{munkbergExtractingTriangular3D2022,hasselgrenShapeLightMaterial2022}   extracts a triangle mesh using Deep Marching Tetrahedra (DMTet)~\cite{shenDeepMarchingTetrahedra2021}.
However, their meshes contain many skinny, "sliver" triangles, making them unsuitable for further processing as observed by concurrent work~\cite{shenFlexibleIsosurfaceExtraction2023}.
In this work we directly extract regular quad meshes.

\begin{table}
    \resizebox{\linewidth}{!}{
        \begin{tabular}{l|llccl}
Method                                                                                & Geometry & Edit.      & Diff.      & Fact.      & Details       \\ 
\hline
NeRF~\cite{mildenhallNeRFRepresentingScenes2020a, mullerInstantNeuralGraphics2022}    & NeurVol  &            & \checkmark &            & Implicit      \\
Neuralangelo~\cite{liNeuralangeloHighFidelityNeural2023}                              & NeurSurf &            & \checkmark &            & Implicit      \\
NeuS~\cite{wangNeuSLearningNeural2021, wangNeuS2FastLearning2022}                     & NeurSurf &            & \checkmark &            & Implicit      \\
Nvdiffrec~\cite{munkbergExtractingTriangular3D2022, hasselgrenShapeLightMaterial2022} & Tri      &            & \checkmark & \checkmark & Normal map    \\
FlexiCubes~\cite{shenFlexibleIsosurfaceExtraction2023}                                & Tri      &            & \checkmark & \checkmark & Normal map    \\
InstantMeshes~\cite{jakobInstantFieldalignedMeshes2015}                               & Quad     & \checkmark &            &            &               \\
Our QUADify                                                                           & Quad     & \checkmark & \checkmark & \checkmark & Displacement 
\end{tabular}

    }
    \caption{
        Taxonomy of methods: Geometry can be a neural volume / surface, triangle or quad-dominant mesh.
        Checkmarks inform if the mesh is easily editable, the method is fully differentiable, can factorize materials \& lighting, and finally how details are realized.
    }
    \label{tab:taxonomy}
\end{table}

\paragraph{Field-aligned quad re-meshing}\label{sec:related-quad-remeshing}
optimizes a smoothly varying orientation field on the surface to extract a quad-dominant mesh from a triangle mesh~\cite{bommesMixedIntegerQuadrangulation2009}.
Paired with a position field aligned to these orientations prescribing the placement of vertices and face connectivity, regularly sized quad faces are extracted~\cite{pietroniReliableFeaturelineDriven2021,lyonParametrizationQuantizationFree2019, jakobInstantFieldalignedMeshes2015, huangQuadriFlowScalableRobust2018}.
InstantMeshes~\cite{jakobInstantFieldalignedMeshes2015} proposes a purely local optimization of these fields on a triangle mesh, while QuadriFlow~\cite{huangQuadriFlowScalableRobust2018} considers a more global formulation, improving the re-meshing quality at the cost of runtime.
However, the quad-dominant meshes extracted by these methods only approximate the input triangle mesh.
In contrast, our work enables differentiating through the re-meshing process, and allows for compensating these approximation errors by adapting the triangle mesh and optimal topology alignment based on the input images.
Tab.~\ref{tab:taxonomy} shows a comparison of these methods.

\section{Preliminaries}

\begin{figure}
    \centering
    \includegraphics[width=0.5\linewidth, trim={8cm 1.3cm 9cm 6cm}, clip]{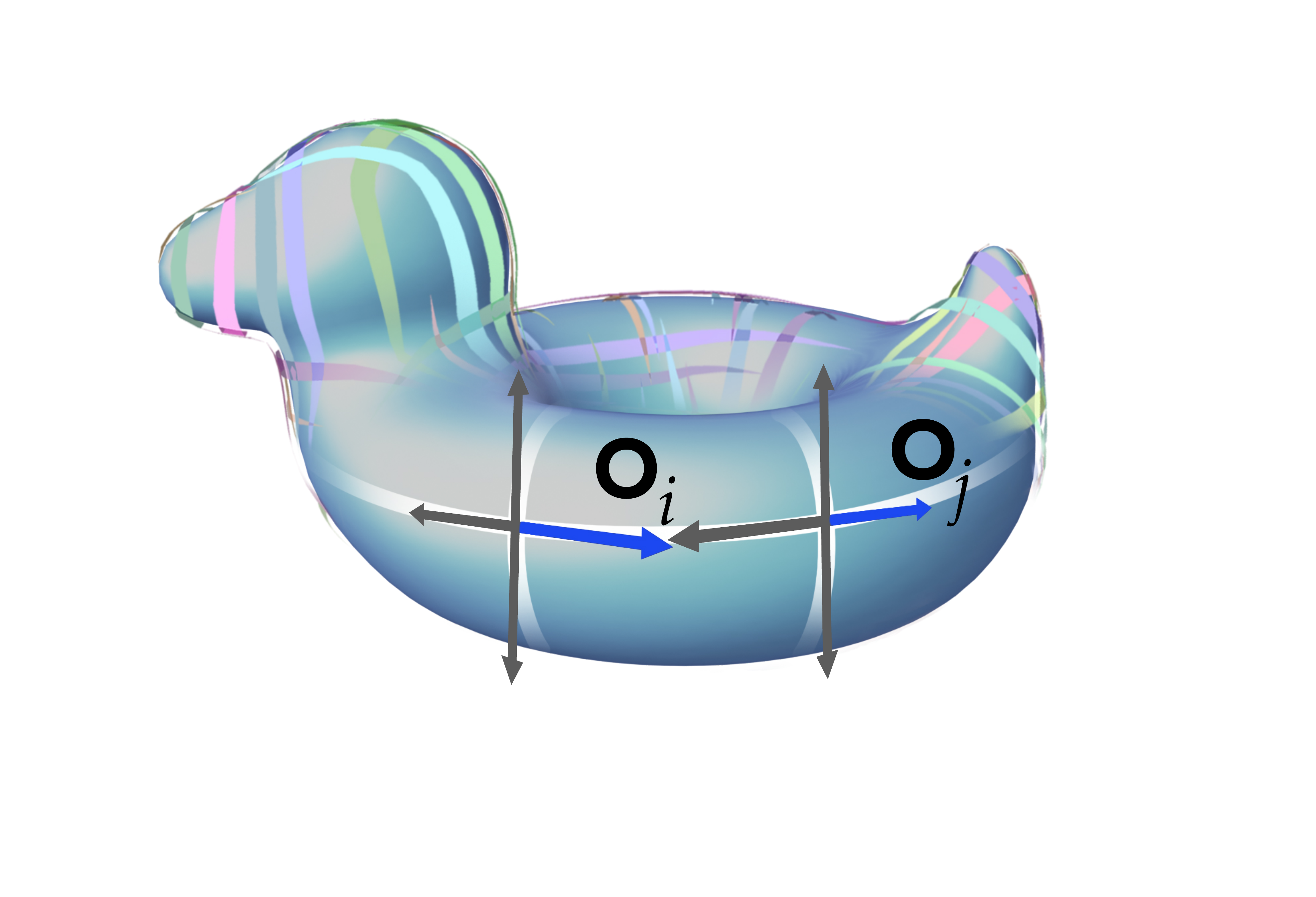}%
    \includegraphics[width=0.5\linewidth, trim={8cm 1.3cm 9cm 6cm}, clip]{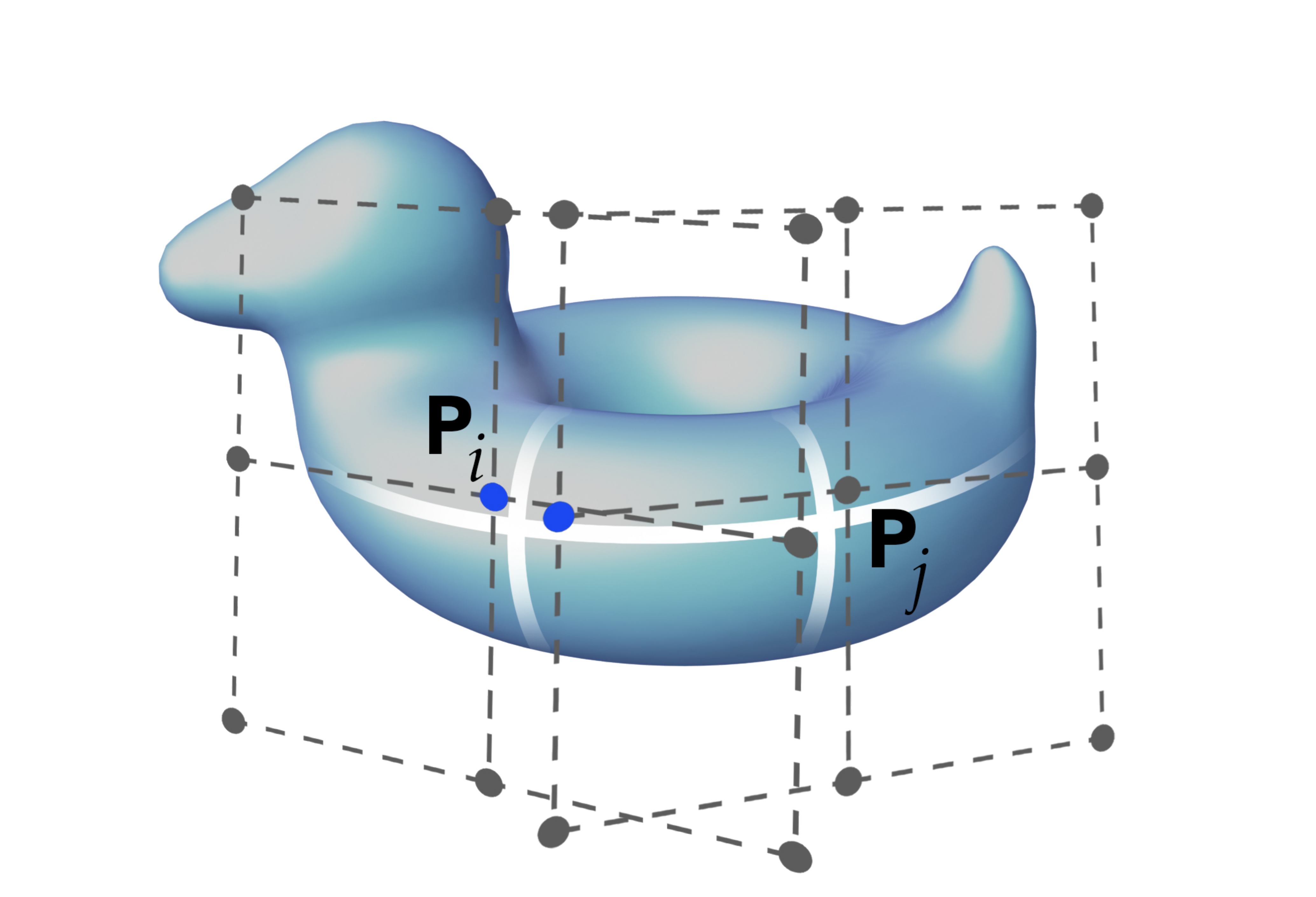}%
    \caption{
        The orientation field (left) defines the dominant direction $\obf_i, \obf_j$ within the symmetry group of each vertex.
        The position field (right) contains lattice points $\pbf_i, \pbf_j$ aligned to $\obf_i, \obf_j$.
    }
    \label{fig:op-fields}
\end{figure}

\paragraph{Neural SDF.}
Using a Signed Distance Field (SDF) to represent an optimizable surface is a common choice, as the surface can implicitly be represented by its zero-level set $\mathcal{S} = \{\xbf \in \mathbb{R}^3 \mid s(\xbf) = 0\}$.
For each position $\xbf$ the SDF $s(\xbf)$ measures the signed distance to the surface, positive outside and negative inside.
Learning such an SDF $s(\xbf)$ has shown to be tractable when parameterized by a Multi-Layer Perceptron (MLP)~\cite{wangNeuSLearningNeural2021,liNeuralangeloHighFidelityNeural2023,wangNeuS2FastLearning2022}.

\paragraph{Multi-resolution hash grid encoding.}
Combining an MLP with a multi-resolution hash-grid encoding to learn $s(\xbf)$ proves to be effective both in terms of representational power and memory consumption~\cite{mullerInstantNeuralGraphics2022,liNeuralangeloHighFidelityNeural2023}.
For each vertex $\xbf$, the hash-grid encoder $\text{enc}(\xbf): \mathbb{R}^3 \rightarrow \mathbb{R}^{f \times d}$ linearly interpolates a feature vector $\textbf{F}_i \in \mathbb{R}^{d}$ from a grid at each level of the hierarchy.
Instead of representing dense feature grids in memory, a spatial hash maps query positions to features, which
get concatenated together to form the final feature vector $\mathbf{F} \in \mathbb{R}^{f \times d}$.
For details, we refer the reader to \cite{mullerInstantNeuralGraphics2022}.

\paragraph{Triangle mesh extraction.}
A mesh is usually extracted with methods such as Marching Cubes (MC) or Marching Tetrahedra (MT) by querying the SDF at the vertices of a discrete voxel grid and linearly approximating the surface location~\cite{lorensenMarchingCubesHigh1987, Doi1991AnEM}.
For any two grid vertices $\xbf_i, \xbf_j$ with $\sign{s(\xbf_i}) \neq \sign{s(\xbf_j)}$ on a shared edge of a cube or tetrahedron,  the surface vertex $\xbf_{ij}$ is computed as:
\begin{equation}\label{equ:marching-cubes}
    \xbf_{ij} = \frac{\xbf_i s(\xbf_j) - \xbf_j s(\xbf_i)}{s(\xbf_j) - s(\xbf_i)}
\end{equation}
Even though the above formulation has a singularity for $s(\xbf_i) = s(\xbf_j)$, Wang et al.~\cite{shenDeepMarchingTetrahedra2021} experimentally show that this case does not occur during optimization.

\paragraph{Orientation field.}
Quad-dominant re-meshing as defined by Jakob et al.~\cite{jakobInstantFieldalignedMeshes2015} first computes a smooth direction field over the triangle mesh surface.
Since a quad face is invariant under $90^\circ$ rotations, orientations need to exhibit the same symmetry shown in Fig.~\ref{fig:op-fields}.
For each vertex $\vbf_i \in \mathcal{V}$ in the triangular mesh, its representative orientation $\obf_i\in\mathbb{R}^3$  defines a symmetry group $\mathcal{R}(\obf_i)$ of four rotations of $\obf_i$ using the matrix $\text{rot}(\nbf_i, \alpha)\in \mathbb{R}^{3\times 3}$ around the vertex normal $\nbf_i$:
\begin{equation}
    \mathcal{R}(\obf_i) = \{
    \text{rot}(\nbf_i, \alpha) \obf_i
    \mid \alpha \in \{0, \pi/2, \pi, 3\pi/2 \}
    \}
\end{equation}
Two orientations $\obf_i, \obf_j$ connected by an edge $(i, j) \in \mathcal{E}$ are considered smooth if they align within the symmetry group:
$
    {\argmin}_{\obf, \kbf}
    \angle (
    \mathcal{R}_{k_{ij}}(\obf_i),
    \mathcal{R}_{k_{ji}}(\obf_j)
    )^2
$.
Where the ambiguity introduced by the symmetry group $\mathcal{R}(\obf_i)$ is explicitly represented by the integer variables $[k_{ij}, k_{ji}, \dots] = \kbf \in [0,3]^{2\mathcal{E}}$, which are chosen to minimize the angle of orientations in $\mathcal{R}(\obf_i), \mathcal{R}(\obf_j)$ respectively.
Importantly, Jakob et al.~\cite{jakobInstantFieldalignedMeshes2015} show that this minimization can be performed explicitly by locally smoothing the orientations on all vertices $\vbf_i$:
\begin{equation}\label{equ:o-opt}
    \obf_i' \leftarrow \obf_i' + \mathcal{R}(\obf_j, k_{ij})
    \qquad
    \obf_i \leftarrow \obf_i' / \| \obf_i' \|
\end{equation}
By updating all orientations $\obf_i$ in parallel, the smoothed orientation field $\obf^*\in\mathbb{R}^{|\mathcal{V}|\times 3}$ can be computed efficiently.

\paragraph{Position field.}
Given a smoothed orientation field and fixed edge length $s \in \mathbb{R}$, an isometric quadrangulation of the surface can be extracted by aligning a lattice with origin $\pbf_i\in\mathbb{R}^3$ at each vertex $\vbf_i$ in direction $\obf_i$, shown in Fig.~\ref{fig:op-fields}.
Similar to the orientation field, the position field is symmetric under integer translations of length $s$ in directions $\obf_i$  and $\obf_i\cross\nbf_i$.
Precisely, all translations $\tbf \in \mathbb{Z}^2$ are symmetric:
\begin{equation}
    \mathcal{T}(\pbf,\nbf, \obf, \tbf) = \pbf + s
    \begin{bmatrix}
        \obf & \obf \cross \nbf
    \end{bmatrix}
    \tbf
\end{equation}
Where $\tbf$ explicitly encodes the lattice point in the symmetry group $\mathcal{T}(\pbf, \nbf, \obf, \tbf)$.
Jakob et al.~\cite{jakobInstantFieldalignedMeshes2015} consider adjacent lattices as smooth if they align in at least a single point.
By computing compatible lattice points $\tbf_{ij}, \tbf_{ji}$ for all edges $(i,j) \in \mathcal{E}$, each vertex is explicitly smoothed:
\begin{equation}\label{equ:p-opt}
    \pbf_i'
    \leftarrow
    \frac{
        \mathcal{T}(\pbf_{i}',\nbf_i, \obf_i, \tbf_{ij}) w_i +
        \mathcal{T}(\pbf_{j},\nbf_j, \obf_j, \tbf_{ji})
    }{w_i+1}
\end{equation}
Where $w_i$ is incremented each time $\pbf_i'$ is visited.
$\pbf_i'$ is then rounded to the nearest lattice point to $\pbf_i$ after processing all edges~\cite{jakobInstantFieldalignedMeshes2015}.
Finally, the smoothed positions $\pbf^*\in\mathbb{R}^{|\mathcal{V}|\times 3}$ define consistent points of the local lattice around each vertex as shown in Fig.~\ref{fig:op-fields}.
Since each lattice is aligned to the smoothed orientation field, the quad-dominant mesh extracted from $\pbf^*$ smoothly aligns to the surface.

\section{Approach}\label{sec:approach}

\begin{figure*}
    \centering
    \includegraphics[height=4cm, trim={2.5cm 11.7cm 1cm 11cm}, clip]{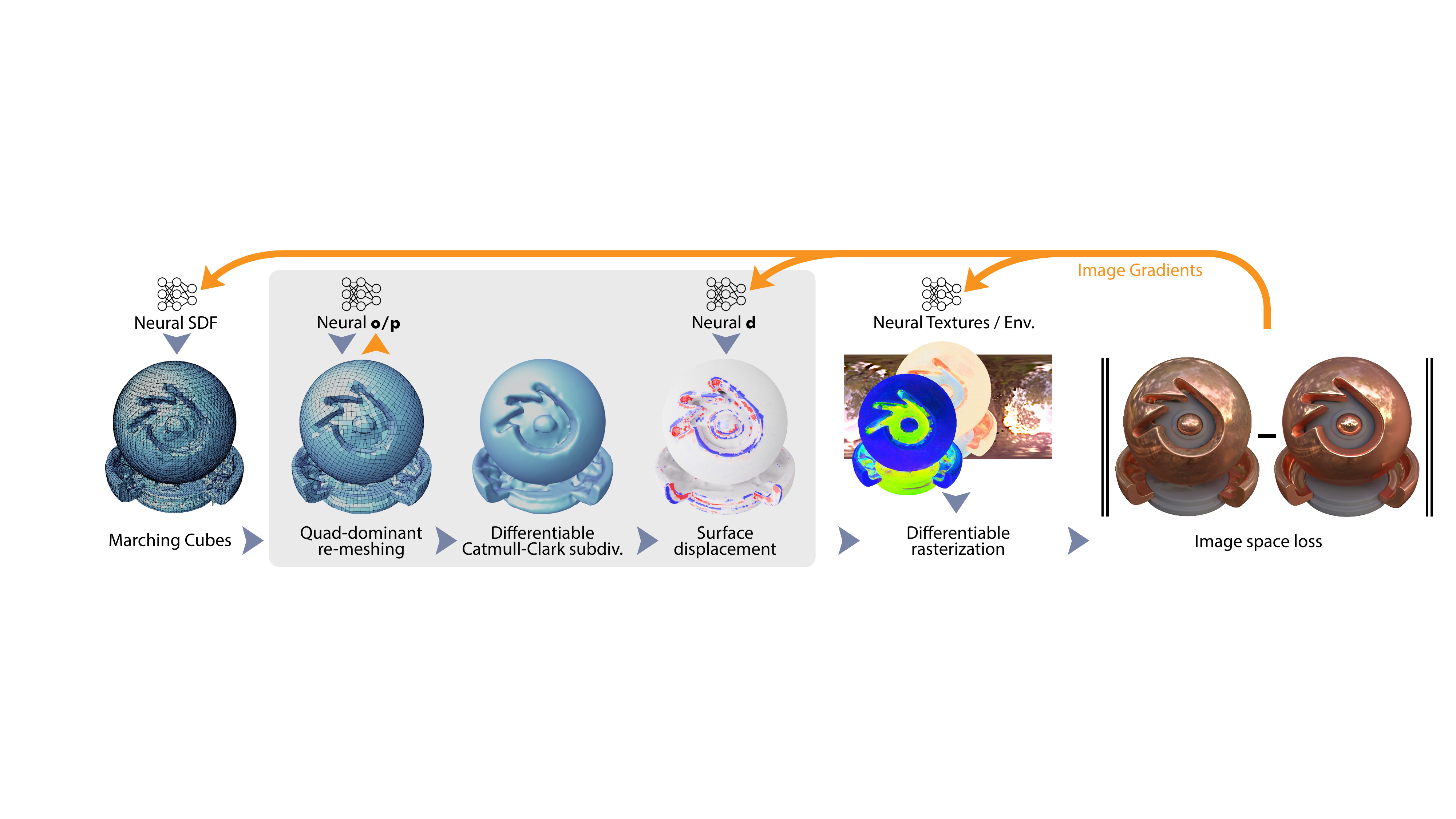}%
    \caption{
        \textbf{Overview of our approach.}
        We jointly learn decomposed geometry, materials, and lighting using only posed 2D images as supervision.
        From a neural SDF, we extract a triangle mesh using differentiable Marching Cubes.
        By self-learning orientation and position fields $\obf / \pbf$, we re-mesh the triangle mesh into a quad-dominant one and subdivide it with Catmull-Clark subdivision.
        On top of this subdivided mesh, we extract pixel-level details using a neural displacement field.
        Finally, we use a differentiable material and lighting model and back-propagate the image space loss.
        Our key contributions are the end-to-end learning of quad-dominant topology enabling subdivision and pixel-level displacement, highlighted in gray.
        3D model from Eduardo Maldonado and env.~probe by Greg Zaal~(CC0).
    }
    \label{fig:pipeline-overview}
\end{figure*}

We present an end-to-end method to extract quad-dominant meshes from multi-view images that allows extracting pixel-level details using displacements.
Our approach is summarized in Fig.~\ref{fig:pipeline-overview}.
Using posed images with foreground masks as supervision, our method directly optimizes for a high-quality quad-dominant mesh while simultaneously extracting decomposed materials and lighting.
Hence, unlike related work in inverse rendering, we directly produce simple, regular geometry suitable for subdivision and displacement.
Our meshes can be easily edited by artists using traditional modeling tools such as Blender~\cite{communityBlender3DModelling2018} shown in the supplementary material.

\subsection{Self-learning of Orientation and Position Fields}\label{subsec:op-self-learning}
The key idea of our approach is a novel combination of re-meshing of a triangle mesh and inverse rendering:
We develop a self-learning formulation to obtain an orientation and position field at each iteration and use these fields to differentiably extract a quad-dominant mesh.
We represent the surface using an MLP-based SDF varying smoothly between iterations which implies that the derived optimal quad-dominant topology also varies smoothly.
Therefore, the smoothed fields are also similar between iterations permitting self-learning them.

\begin{figure*}
    \centering
    \includegraphics[width=\textwidth]{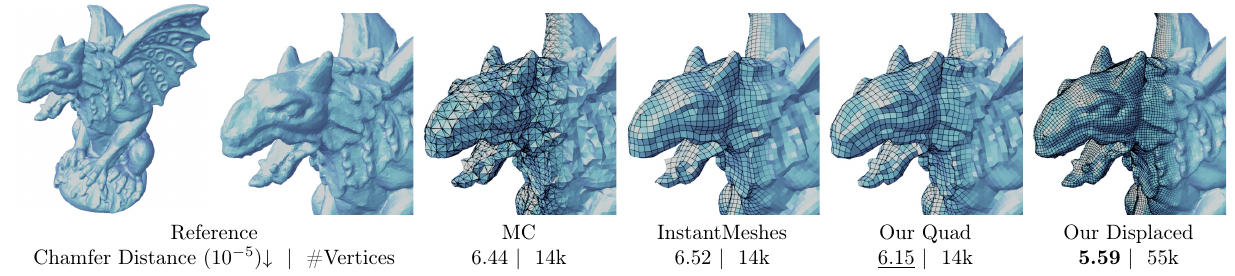}
    \caption{
        Mesh extraction from depth and mask images via SDF supervision by the reference mesh~\cite{mylesRobustFieldalignedGlobal2014}.
        We extract meshes at matching vertex counts across methods and report Chamfer distance wrt.~the reference mesh.
        Differentiable Marching Cubes (MC)~\cite{lorensenMarchingCubesHigh1987} reconstructs the surface but fails to align topology to surface features.
        Re-meshing the MC mesh using InstantMeshes~\cite{jakobInstantFieldalignedMeshes2015} as a post-processing step aligns quad faces to the surface but is not differentiable and, therefore, cannot account for surface errors introduced by re-meshing.
        Our method also extracts a quad-dominant mesh while end-to-end optimizing the underlying SDF for reconstruction accuracy.
        Fine details can be extracted by differentiably subdividing and displacing our quad-dominant mesh.
        The Gargoyle model is from Myles et al.~\cite{mylesRobustFieldalignedGlobal2014}.
    }
    \label{fig:differentiable-meshing}
\end{figure*}

Optimizing the SDF jointly with the orientation and position fields has two advantages:
Firstly, since the SDF is constantly changing during optimization, so is the topology of the triangle input mesh extracted using Marching Cubes.
As the explicit field smoothing in Eq.~\ref{equ:o-opt} and Eq.~\ref{equ:p-opt} relies on the local topology of the triangle mesh to smooth the orientation and position fields, jointly learning the SDF implicitly regularizes this smoothing.
This prevents the local smoothing iterations from getting stuck in local minima, as noted by Jakob et al.~\cite{jakobInstantFieldalignedMeshes2015}.
Secondly, re-meshing slightly changes the surface location of the triangle input mesh by placing freely rotated quad faces on the surface.
This error can be compensated by the SDF, as shown in Fig.~\ref{fig:differentiable-meshing}.

In the following, we introduce our self-learning re-formulation of field-aligned re-meshing~\cite{jakobInstantFieldalignedMeshes2015}.
By using a world-space $\obf$-MLP and $\pbf$-MLP  to learn the fields, we jointly optimize surface and topology.

\textbf{Orientation field self-learning.}
At each iteration, the $\obf$-MLP predicts the initial value $\hat{\obf}_i$ for the orientation smoothing in Eq.~\ref{equ:o-opt} at each vertex $\vbf_i$ of the triangle mesh:
\begin{equation}
    \hat{\obf}_i \leftarrow \obf\text{-MLP}(\vbf_i)
    \quad
    \hat{\obf}_i \leftarrow \frac
    {\hat{\obf}_i - \nbf_i \dotprod{\hat{\obf}_i}{\nbf_i}}
    {\|\hat{\obf}_i - \nbf_i \dotprod{\hat{\obf}_i}{\nbf_i} \|}
\end{equation}
Since $\hat{\obf}_i \in \mathbb{R}^3$ is a normalized vector in the tangent plane of $\vbf_i$, it only has one degree-of-freedom.
However, we found a full 3D representation of $\hat{\obf}_i$ could be more effectively learned by the $\obf$-MLP.
To supervise this network, we explicitly consider the $\pi / 2$-symmetry of the orientation field in the loss, since all integer rotations $\mathcal{R}(\obf)$ around normal $\nbf_i$ represent the same quad face orientation.
Therefore, we base our self-learning loss on the von-Mises distribution $1 - \exp(\cos \theta - 1)$~\cite{mardia2009directional} with an increased winding frequency similar to  Dielen et al.~\cite{dielenLearningDirectionFields2021}:
\begin{equation}\label{equ:wrapped-van-mises}
    \begin{split}
        \mathcal{L}_o(\hat{\obf}, \obf^*) & =1 - \frac{1}{|\mathcal{V}|} \sum_{i \in \mathcal{V}} \exp( \cos(4\theta_i) - 1 )
    \end{split}
\end{equation}
Where $\theta_i$ is the angle between $\hat{\obf}_i$  and $\obf^*_i$ which is minimized within the symmetry group.
$\mathcal{L}_\text{o}$ can be computed efficiently as shown in the supplementary material.

\textbf{Position field self-learning.}
We use a similar $\pbf$-MLP to predict an initial position offset for each input vertex:
\begin{equation}
    \hat{\pbf}_i \leftarrow \tanh(\pbf\text{-MLP}(\vbf_i))
    \quad
    \hat{\pbf}_i \leftarrow \vbf_i + s \mathbf{T}_i \hat{\pbf}_i \in \mathbb{R}^3
\end{equation}
Where the 2D offset $\hat{\pbf}_i$ is projected to the tangent plane of $\vbf_i$ using the projection matrix $\mathbf{T}_i \in \mathbb{R}^{3\times 2}$, scaled by the re-meshing length $s$, and used as the initial value for position smoothing.
Importantly,  $\mathbf{T}_i$ is independent of  $\obf_i$, decoupling self-learning of $\hat{\pbf}_i$  from the orientation $\obf^*_i$.
Measuring the deviation of the predicted position $\hat{\pbf}_i$ and the smoothed one $\pbf_i^*$ is done in tangent space since both are two degree-of-freedom quantities.
However, the two tangent spaces of $\hat{\pbf}_i$ and $\pbf_i$ generally do not have the same basis due to the projection $\mathbf{T}_i$.
So we project both to the lattice aligned with $\obf_i^*$ before measuring the deviation:
\begin{equation}
    \mathcal{L}_p(\hat{\pbf}, \pbf^*) =
    \frac{1}{|\mathcal{V}|}
    \sum_{i \in \mathcal{V}}
    \norm{
        \frac{1}{s}
        \begin{bmatrix}
            {\obf^*_i}^T \\
            (\obf^*_i \cross \nbf_i)^T
        \end{bmatrix}
        (\hat{\pbf}_i - \pbf_i^*)
    }^2
\end{equation}

\begin{figure}
    \centering
    \includegraphics[width=0.8\linewidth, trim ={1.3cm 22.2cm 5.5cm 2cm}, clip]{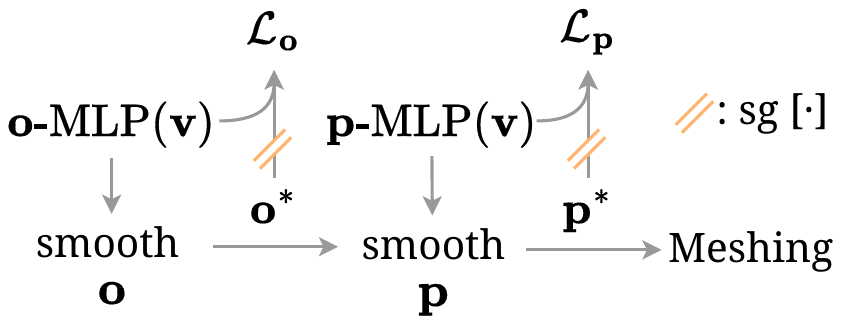}
    \caption{
        The self-learning losses $\mathcal{L}_o$ and $\mathcal{L}_p$ supervise the orientation and position field, respectively, by treating $\obf^*$ and $\pbf^*$ as constants derived by smoothing from the predicted initial fields.
    }
    \label{fig:op-opt}
\end{figure}

\textbf{Combined loss.}
To learn both fields jointly, we combine both losses in the $\mathcal{L}_{op}$ loss on the smoothed fields:
\begin{equation}
    \mathcal{L}_{op} = \mathcal{L}_o(\hat{\obf}, \stopgrad{\obf^*}) + \mathcal{L}_p(\hat{\pbf}, \stopgrad{\pbf^*})
\end{equation}
By using the stop-gradient operation $\stopgrad{\cdot}$ on the smoothed fields $\obf^*, \pbf^*$, we force the MLPs to self-learn the fields from their predictions $\hat{\obf}, \hat{\pbf}$, as illustrated in Fig.~\ref{fig:op-opt}.

\textbf{Differentiation at the optimum.}
Since we re-mesh the Marching Cubes mesh at each iteration, gradients need to be back-propagated from the quad-dominant mesh to the triangle input mesh, in turn supervising the SDF.
However, the orientation and position fields can change drastically during field smoothing, causing unwanted gradients.
As we run multiple explicit smoothing steps in Eq.~\ref{equ:o-opt} and Eq.~\ref{equ:p-opt} each iteration, the gradients of the smoothing process fail to supervise the SDF, as shown in~Sec.~\ref{sec:ablation}.

To still propagate meaningful gradients through the field smoothing and supervise the SDF, even if self-learning has not yet converged, we skip these smoothing gradients.
Intuitively, by assuming the inputs to the field smoothing are already optimal, i.e.~$\hat{\obf} = \obf^*$ and $\hat{\pbf} = \pbf^*$, gradients of the smoothing process can be removed.
We enforce this is assumption by copying gradients on the smoothed fields to the initial values similar to Vector Quantization~\cite{oordNeuralDiscreteRepresentation2018}:
\begin{equation}
    \obf^* \leftarrow \hat{\obf}  + \stopgrad{\obf^* - \hat{\obf}}
    \qquad
    \pbf^* \leftarrow \hat{\pbf}  + \stopgrad{\pbf^* - \hat{\pbf}}
\end{equation}
During forward computation, the above equation evaluates to the identity: $\obf^* \leftarrow \obf^*$, $\pbf^* \leftarrow \pbf^*$, while the gradients of the smoothed fields get assigned to the respective initial values skipping the field smoothing.
Doing so allows for learning the surface location jointly with field smoothing.

\textbf{Quad-dominant face extraction.}\label{subsec:quad-dominant-face-extraction}
After orientation and position field smoothing, we extract a quad-dominant mesh from the position field by collapsing edges referring to the same lattice points, following Jakob et al.~\cite{jakobInstantFieldalignedMeshes2015}.
Since collapsing edges is a discrete process, we do not track gradients w.r.t the clustering but only the merged quad vertices.

\subsection{Pixel-level Subdivision \& Displacement}\label{sec:catmull-clark-subdivision}
Inspired by production renderers~\cite{burleyDesignEvolutionDisney2018}, we represent small-scale details below the re-meshing edge length $s$ using Catmull-Clark subdivision~\cite{catmullRecursivelyGeneratedBspline1978,dupuyHalfedgeRefinementRule2021} and vector displacement, as shown in Fig.~\ref{fig:pipeline-overview}.
In contrast to previous methods, we extract pixel-level details by displacing the learned geometry and do not rely on shading tricks such as normal maps.

Following the algorithm by Dupuy et al~\cite{dupuyHalfedgeRefinementRule2021}, we iteratively subdivide the quad-dominant mesh while tracking gradients.
Since subdivision only refines the re-meshed surface and not the voxel grid, we can efficiently subdivide each face until it reaches the size of individual pixels in the reference image (typically after two subdivision steps).
Small-scale details are extracted by jointly learning a displacement field on the subdivision surface:
\begin{equation}
    \vbf_i \leftarrow \vbf_i + \dbf(\vbf_i)
    \qquad
    \dbf(\vbf_i) = \frac{s}{2} \tanh(\dbf\text{-MLP}(\vbf_i))
\end{equation}
Each vertex is perturbed by the displacement $\dbf(\vbf_i)\in \mathbb{R}^3$, chosen such that only details smaller than the quad faces are extracted by displacement, as shown in Fig.~\ref{fig:nerf_synthetic_qualitative}.
This implicitly decomposes the surface into a low-frequency mesh with a high-frequency displacement.

\subsection{Optimization \& Implementation}\label{sec:implementation}

\textbf{Losses.}
Let $\theta$ be our optimization parameters, including SDF, $\obf, \pbf$ fields, materials and light probe.
Given reference images $I^\text{ref}_i$ with camera pose $T_i\in \mathbb{R}^{4 \times 4}$ we minimize the empirical risk by rendering an image $I^\theta(T)$ using a differentiable renderer~\cite{laineModularPrimitivesHighPerformance2020}:
$\argmin_\theta \mathbb{E}_T [ \mathcal{L}_\text{total} (I^\theta(T), I^\text{ref}(T)) ]$.
Where $\mathcal{L}_\text{total} = \mathcal{L}_\text{img} + \mathcal{L}_\text{mask} + \lambda_{op} \mathcal{L}_\text{op} +\lambda_\text{reg} \mathcal{L}_\text{reg}$ are an image space loss ($\|\cdot\|_1$ on tonemapped colors), mask loss ($\|\cdot\|_2^2$) the field loss and regularizers as used by Nvdiffrec~\cite{munkbergExtractingTriangular3D2022}.
We give details in the supplementary material.

\textbf{Materials and Lighting.}
We use the physically-based (PBR) material model by Disney~\cite{burleyPhysicallyBasedShading2012} commonly used in differentiable rendering~\cite{hasselgrenShapeLightMaterial2022,zhangPhySGInverseRendering2021,hasselgrenAppearanceDrivenAutomatic3D2021}.
We adopt the shading model of Nvdiffrec~\cite{munkbergExtractingTriangular3D2022} and represent materials with a diffuse $\kd$ and specular term $\korm$ learned by a world-space MLP.
Current rendering pipelines store materials as 2D textures on the surface, requiring a 2D parametrization on the mesh~\cite{burleyDesignEvolutionDisney2018}.
This is incompatible with the world-space texturing used during optimization.
Therefore, we follow Nvdiffrec and reparametrize the model once the surface and materials have converged.
We generate unique texture coordinates using Blender~\cite{communityBlender3DModelling2018}, initialize 2D textures $(\kd, \korm, \dbf)$ from the world-space MLPs and continue optimizing using frozen topology.
Details in the supplementary material.

\textbf{Progressive level of detail.}
During optimization, we iteratively enable the levels of our SDF and material hash encoding, effectively regularizing the surface reconstruction by first fitting low-frequency surface features and then learning high-frequency ones~\cite{liNeuralangeloHighFidelityNeural2023,wangNeuS2FastLearning2022,yifanGeometryConsistentNeuralShape2022}.

Enabling the finest subdivision level throughout the surface optimization causes the surface to get stuck in local minima, especially in concave regions.
Since each subdivided vertex is the weighted average of neighboring vertices in the next coarser subdivision level, gradients on the vertices of the finer subdivision level contribute to multiple vertices in the coarser level.
So, vertex gradients at the coarse level are an average of the gradients on the fine level.
The resulting coarse-level average is not meaningful since the gradients of neighboring vertices are substantially different if the reconstruction error is large.
We sidestep this limitation by progressively enabling subdivision levels and displacement only once the surface has converged.

\section{Experiments}
This section evaluates our method on various applications.
First, we compare with state-of-the-art mesh extraction methods in view interpolation and surface accuracy.
To emphasize that our method is a drop-in replacement for current iso-surfacing approaches, we evaluate the quality of extracted meshes through differentiable iso-surfacing methods: Marching Cubes (MC)~\cite{lorensenMarchingCubesHigh1987}, DMTet~\cite{shenDeepMarchingTetrahedra2021}, and the concurrent work FlexiCubes~\cite{shenFlexibleIsosurfaceExtraction2023}.
Then we compare our quad-dominant meshes to DMTet for artifact-free subdivision and displacement.
Finally, we ablate our $\obf/\pbf$ self-learning.

\subsection{Inverse Rendering of Quad-dominant Meshes}\label{sec:view-iterpolation}

\begin{table}
    \centering
    \resizebox{\linewidth}{!}{
        {
\setlength{\tabcolsep}{4pt}
\begin{tabular}{l|ccc|cc}
     & \multicolumn{3}{c}{View Interpolation} & \multicolumn{2}{c}{Geometry}                                                                               \\\
     & PSNR\textuparrow                       & SSIM\textuparrow             & LPIPS\textdownarrow & vis. CD\textdownarrow ($10^{-2}$) & \#V ($10^3$)\textdownarrow \\
    \hline
    \vspace*{-0.3cm}
    \begin{filecontents*}{data/nerf_synthetic_view_interpolation.csv}
Scene,psnr,ssim,lpips,viscd,vertices
Nvdiffrec,\textbf{29.06},\textbf{0.939},\textbf{0.078},7.8,\underline{40}
Nvdiffrecmc,26.56,0.913,0.115,5.5,42
FlexiCubes,\underline{28.95},\underline{0.936},\underline{0.082},3.3,52
Our Quad \textbar~Disp.,27.96,0.933,0.083,\underline{3.2} \textbar~\textbf{3.0},\textbf{32} \textbar~516
\end{filecontents*}
\csvreader[head to column names,
    ]{data/nerf_synthetic_view_interpolation.csv}{}%
    {                                                                                                                                                      \\ \Scene & \psnr & \ssim & \lpips & \viscd & \vertices } \\
\end{tabular}
}

    }
    \caption{
        Mesh rendering quality metrics averaged over all scenes in the NeRF Synthetic dataset~\cite{mildenhallNeRFRepresentingScenes2020a}.
        We re-trained Nvdiffrec~\cite{munkbergExtractingTriangular3D2022}, NvdiffrecMC~\cite{hasselgrenShapeLightMaterial2022}, and FlexiCubes~\cite{shenFlexibleIsosurfaceExtraction2023} using public source code.
        Our scores are competitive while enabling edible meshes.
    }
    \label{tab:nerf_synthetic_view_interpolation}
\end{table}

\begin{figure}
    \centering
    \includegraphics[width=\linewidth]{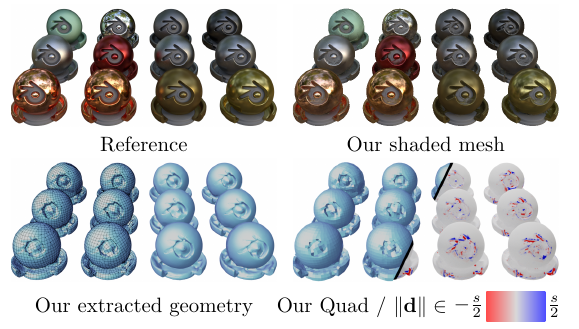}
    \caption{
        Mesh extraction results on the \textsc{Materials} scene reconstructed from 100 images from the NeRF Synthetic dataset~\cite{mildenhallNeRFRepresentingScenes2020a}.
    }
    \label{fig:nerf_synthetic_qualitative}
\end{figure}

\textbf{Synthetic datasets.}
We show view interpolation and geometric results on the NeRF Synthetic dataset~\cite{mildenhallNeRFRepresentingScenes2020a} in Tab.~\ref{tab:nerf_synthetic_view_interpolation} and show a qualitative example of the \textsc{Materials} scene in Fig.~\ref{fig:nerf_synthetic_qualitative}.
Per-scene results are included in the supplementary material.
Even though view interpolation is not the main focus of our method, it performs consistently on par with Nvdiffrec in PSNR.
Perceptually-based metrics (SSIM and LPIPS) are even closer between all methods since slight inaccuracies in the silhouette of an object are less detrimental to these metrics.
Comparing visible Chamfer Distance (vis.~CD) highlights the advantage of aligning quad faces with the object surface:
The quad-dominant mesh (Our Quad) improves reconstruction accuracy compared to related methods while using fewer vertices.
Adding two subdivision levels and displacement (Our Disp.) allows our method to recover fine details, decreasing vis.~CD even further.
Notably, the increased vertex count due to subdivision and displacement does not hinder mesh editability, as it can be efficiently computed during rendering~\cite{thonatTessellationfreeDisplacementMapping2021, niessnerAnalyticDisplacementMapping2013}.

\begin{figure*}
    \centering
    \includegraphics[width=\linewidth]{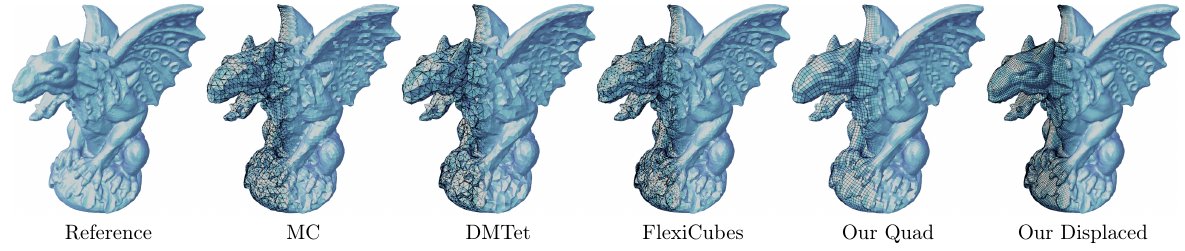}
    \caption{
        Visual comparison of different mesh extraction techniques.
        Our displaced and quad-dominant meshes, Marching Cubes (MC), DMTet~\cite{shenDeepMarchingTetrahedra2021} and FlexiCubes~\cite{shenFlexibleIsosurfaceExtraction2023} are generated by directly supervising predicted geometry with depth and mask losses on the ground truth.
        Our meshes show clear alignment of the quad faces to object features and extraction of surface details visible in the displaced surfaces.
    }
    \label{fig:myles_qualitative}
\end{figure*}

We continuously deform the MLP SDF initialized to a sphere to fit the target shape as opposed to random initialization, which allows for re-using the orientation and position fields between iterations.
Yet, when supervised with rasterization~\cite{laineModularPrimitivesHighPerformance2020} instead of volume rendering~\cite{liNeuralangeloHighFidelityNeural2023,wangNeuSLearningNeural2021,wangNeuS2FastLearning2022}, the optimization can get stuck in local minima in poorly observed regions causing local inconsistencies.
These artifacts are visible e.g.~in the \textsc{Ficus} scene and get picked up by visual metrics evaluating the full-size rendered images.

\begin{figure}
    \centering
    \includegraphics[width=0.85\linewidth]{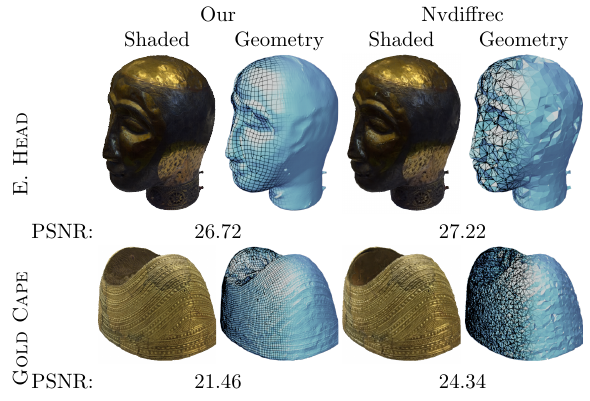}
    \caption{
        Reconstruction on the real-world dataset from NeRD~\cite{bossNeRDNeuralReflectance2021a}, comparing our results with Nvdiffrec.
        Results for Nvdiffrec were re-trained from public source code.
        Our method extracts \textit{regular} base geometry while recovering more fine details than Nvdiffrec, such as the groves in the \textsc{Gold Cape} scene as displacement.
    }
    \label{fig:nerd_qualitative}
\end{figure}

\textbf{Real-world datasets.}
We provide reconstructions on two scenes from the NeRD dataset~\cite{bossNeRDNeuralReflectance2021a} captured at diverse viewpoints with automatically generated (inaccurate) masks.
We show qualitative view interpolation results in Fig.~\ref{fig:nerd_qualitative} and visually compare the extracted geometry.
Meshes extracted by our method are much smoother than the ones by Nvdiffrec,
since we parametrize the SDF with an MLP instead of per vertex.
Additionally, we progressively enable details as described in Sec.~\ref{sec:implementation} while constraining small-scale details to this smooth surface through displacement.

View interpolation scores are similar between both methods, but our method extracts more fine detail in geometry.
However, on the \textsc{Gold Cape} scene, our method cannot recover the hole in this crown-like object due to our SDF parametrization continuously fitting a sphere to the observations.
This causes a 3 dB drop in PSNR averaged over all views.
However, the reconstruction is still accurate from frontal views, and we attribute this failure to inconsistent foreground separation of this hole in the dataset~\cite{munkbergExtractingTriangular3D2022,bossNeRDNeuralReflectance2021a}.

\subsection{Mesh Reconstruction}\label{sec:mesh-reconstruction}

\begin{table}
    \centering
    \resizebox{\linewidth}{!}{
        \begin{tabular}{l|cccccc}%
    Method & CD($10^{-5}$)\textdownarrow & F1\textuparrow  & AR\textgreater 4(\%)\textdownarrow & RR\textgreater 4(\%)\textdownarrow & \#V($10^3$)  \\
    \hline
    \vspace*{-0.3cm}
    \begin{filecontents*}{data/myles_metric_table.csv}
scene,chamfer1,chamfer2,recall,precision,f1,echamfer1,echamfer2,erecall,eprecision,ef1,aspectRatio,radiusRatio,minAngle,faces,tris,vertices,meanEdgeLength,grid
MC,0.01,5.22,0.66,0.66,0.66,0.06,1.27,0.22,0.19,0.26,12.02,12.01,12.16,20.76,20.76,10.34,3.19,64
DMTet,0.01,5.23,0.67,0.67,0.67,0.08,2.72,0.28,0.25,0.32,16.89,16.32,17.38,21.86,21.86,10.92,3.01,80
FlexiCubes,0.01,\underline{4.87},0.69,0.69,\underline{0.69},0.08,3.46,0.39,0.31,0.39,6.69,8.26,5.77,23.73,23.73,11.87,2.77,64
Our Quad,0.01,4.96,0.67,0.67,0.67,0.08,3.12,0.28,0.22,0.30,\textbf{0.00},\textbf{0.24},0.00,10.53,21.20,10.66,2.58,110
Our Disp.,0.01,\textbf{4.63},0.70,0.70,\textbf{0.70},0.03,0.86,0.41,0.42,0.47,\underline{0.22},\underline{0.88},0.10,42.73,85.51,42.75,1.28,110
\end{filecontents*}
\csvreader[head to column names]{data/myles_metric_table.csv}{3=\chamfer, 6=\fone, 8=\echamfer, 11=\efone}%
    {                                                                                                                          \\
    \scene & \chamfer                    & \fone         & \aspectRatio             & \radiusRatio             & \vertices   }
\end{tabular}

    }
    \caption{
        Quantitative results on mesh reconstruction on 79 objects from the Myles dataset~\cite{mylesRobustFieldalignedGlobal2014}.
        We report the following metrics:
        Chamfer Distance (CD), F1 Score, outlier percentage of Aspect Ratio (AR) \& Radius Ratio (RR), and number of vertices (\#V).
    }
    \label{tab:myles_metrics}
\end{table}

To compare the quality of meshes extracted with our method without artifacts introduced by inverse rendering, we follow the idealized experiment setup of Shen et al.~\cite{shenFlexibleIsosurfaceExtraction2023}:
The reconstruction is supervised by rendering depth and mask images and directly supervising the SDF at 1000 points randomly sampled from the reference mesh.
Details on the training setup are in the supplementary material.
We select the same 79 shapes~\cite{shenFlexibleIsosurfaceExtraction2023} from the dataset collected by Myles et al.~\cite{mylesRobustFieldalignedGlobal2014} consisting of diverse shapes ranging from 3D scans to CAD models.

\begin{figure}
    \centering
    \includegraphics[width=\linewidth]{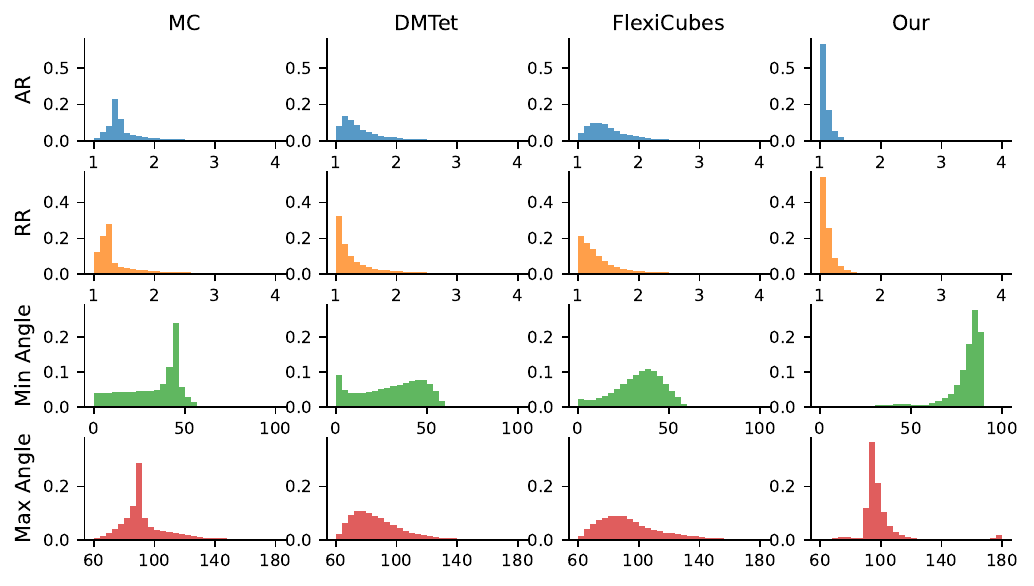}
    \caption{
        Qualitative comparison of Angle Ratio, Radius Ratio, and minimal and maximal face angles on all 79 objects.
        Our method extracts clean editable meshes with significantly more equilateral faces, resulting in lower AR and RR (rows 1 and 2) and face angles concentrated around 90 degrees (rows 3 and 4).
    }
    \label{fig:myles_face_angles}
\end{figure}

We show results in Tab.~\ref{tab:myles_metrics} and a visual example in Fig.~\ref{fig:myles_qualitative}.
Compared to DMTet~\cite{shenDeepMarchingTetrahedra2021}, Marching Cubes (MC)~\cite{lorensenMarchingCubesHigh1987}, and the concurrent work FlexiCubes (FC)~\cite{shenFlexibleIsosurfaceExtraction2023} our method is the only one extracting quad-dominant meshes.
Since our quadrangular faces are much more regular than the triangle ones extracted with either related work, our method almost eliminates faces with Aspect Ratio (AR) and Radius Ratio (RR) above the commonly accepted threshold of 4, shown in Tab.~\ref{tab:myles_metrics} and Fig.~\ref{fig:myles_face_angles}.
Meanwhile, the Chamfer Distance (CD) of the quad-dominant mesh (Our Quad) is consistently on par and surpasses all baselines when subdividing it once and adding displacement (Our Disp).

Reconstruction accuracy strongly depends on the mesh resolution.
Therefore, to fairly compare methods, we match the number of vertices between methods by varying the SDF grid resolution, following Huang et al.~\cite{shenFlexibleIsosurfaceExtraction2023}.

\subsection{Displacement on Triangle vs.~Quad Meshes}

\begin{figure}
    \centering
    \includegraphics[width=\linewidth]{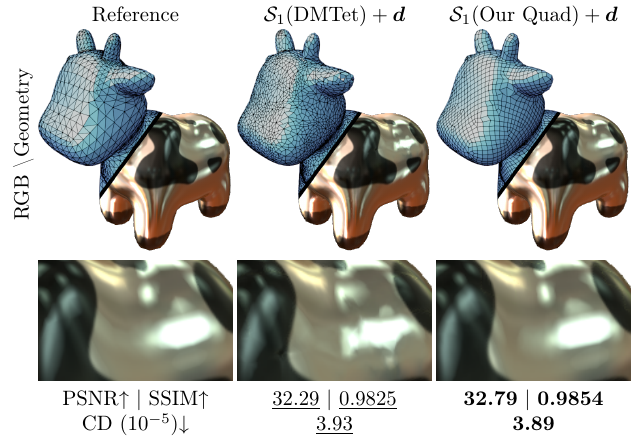}
    \caption{
        Visual artifacts from subdividing and displacing DMTet vs.~our quad-dominant mesh.
        Both are trained on a vast amount of 2D observations (40k views) with known lighting.
        We optimize the base DMTet and our quad mesh for 1000 steps each, then apply one subdivision level $\mathcal{S}_1$ and displacement $\dbf$, then run another 4000 steps.
        View interpolation metrics are the mean of 100 test images.
        Spot by Keenan Crane~\cite{crane2013robust}.
    }
    \label{fig:clean_subdivision}
\end{figure}

In Fig.~\ref{fig:clean_subdivision}, we compare subdividing and displacing a triangle mesh from DMTet with our Quad-dominant mesh.
Subdividing the triangle DMTet mesh with Catmull-Clark subdivision creates irregularly sized faces due to skinny triangles visible as shading artifacts.
Displacing the subdivision surface removes some artifacts but fails to accurately reconstruct the reflected highlights of the reference.
Our quad-dominant topology does not suffer from these artifacts, resulting in smoother shading and improved reconstruction.

\subsection{Ablations}\label{sec:ablation}

\begin{figure}
    \centering
    \includegraphics[width=\linewidth]{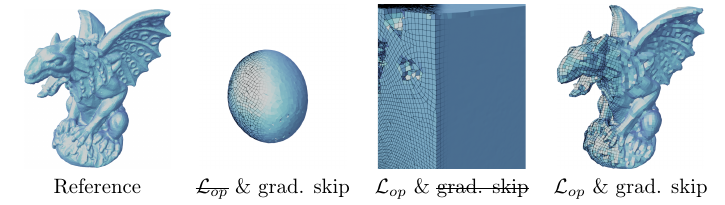}
    \caption{
        Ablation results. Self-learning the orientation and position fields with $\mathcal{L}_{op}$ is required to reconstruct the object and faces to align to surface features.
        Gradient skipping is essential to propagating meaningful gradients to the SDF.
    }
    \label{fig:ablations}
\end{figure}

\textbf{Self-learning.}
In Fig.~\ref{fig:ablations}, we ablate the field self-learning introduced in Sec.~\ref{subsec:op-self-learning}.
Learning the orientation and position fields with $\mathcal{L}_{op}$ is crucial to reconstructing the reference shape and aligning topology to surface features.
Without $\mathcal{L}_{op}$ the optimization cannot progress from its spherical initialization due to both fields changing significantly each iteration when re-initialized randomly.
This causes the surface location to flicker and therefore fails to back-propagate consistent gradients to the SDF.

\textbf{Gradient skipping.}
At each iteration, we perform six explicit smoothing steps of the orientation and position field but do not track gradients for the smoothing iterations.
In Fig.~\ref{fig:ablations}, we show the necessity of skipping gradients during smoothing, as the surface shape cannot be reconstructed without it.
We experimentally found skipping smoothing gradients to be an effective solution for convergence issues.

\section{Conclusion and Future Work}

In summary, we propose a method to extract coarse quad-dominant meshes with pixel-level displacement from images by end-to-end optimizing the appearance of the rendered mesh.
Our QUADify results surpass state-of-the-art in geometric accuracy while reconstructing much more regular meshes, enabling artifact-free subdivision and displacement to extract pixel-level details previously only possible at excessive voxel resolutions.
By design, our method directly extracts objects compatible with rendering and game engines, enabling a multitude of applications and significantly simplifying workflows by automatically extracting meshes closer to those created by human artists.
Re-meshing covers the triangle mesh with coarser quad-faces, decreasing the geometry resolution compared to the input triangle mesh, and requires a continuous surface throughout the optimization.
Therefore, we do not use a discrete per-vertex SDF but a continuous MLP-based one, which is more prone to getting stuck in local minima, especially in concave regions.
In future work, we hope to address this limitation and improve the reconstruction of challenging scenes.

\paragraph{Acknowledgements}
We thank Seyedmorteza Sadat, Guilherme Haetinger, and Rajesh Sharma for many insightful discussions as well as Doriano vanEssen and Violaine Fayolle for their help with visualization!

\newpage
{
    \small
    \bibliographystyle{ieeenat_fullname}
    \bibliography{bibliography}
}

\clearpage
\renewcommand{\footnotesize}{\scriptsize}

\setcounter{page}{1}
\maketitlesupplementary

\section{Further Applications}\label{appx:further-applications}

\subsection{Soft-Body Physics Simulation}

\begin{figure}
      \centering
      \includegraphics[width=\linewidth]{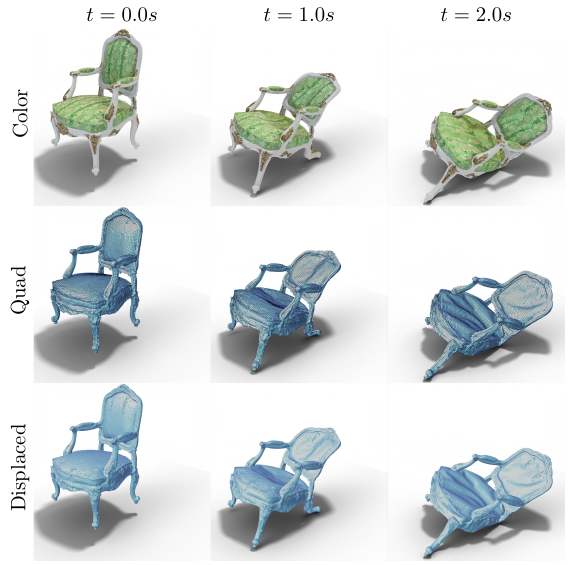}
      \caption{
            Soft-body physics simulation. We use the quad-dominant mesh of the \textsc{Chair} scene extracted from 100 images in the NeRF Synthetic~\cite{mildenhallNeRFRepresentingScenes2020a} dataset in a soft-body physics simulation (top), simulated and rendered using Blender~\cite{communityBlender3DModelling2018}.
            With minimal pre-processing, just removing disconnected internal geometry before running the simulation, we compute deformations on our extracted quad mesh (Quad).
            Subdivision and displacement can be applied after the simulation to recover pixel-level details, which would be infeasible to directly include in the physics simulation due to the increased geometric complexity (Displaced).
      }
      \label{fig:soft_body}
\end{figure}

A direct application of quad-dominant meshes is using them for simulation in a physics engine since their regular topology lends itself well to force propagation on the mesh.
Particularly for soft-body physics, a regular arrangement of faces is crucial to achieve consistent deformations~ \cite{pumarolaDNeRFNeuralRadiance2021,zhaoHumanPerformanceModeling2022}.
Since our meshes consist of such regularly arranged isometric faces, they are particularly well-suited to soft-body physics simulation.
In Fig.~\ref{fig:soft_body}, we show the results of using one of our quad-dominant meshes in such a physics simulation performed in Blender~\cite{communityBlender3DModelling2018}.
Since the extracted mesh is lightweight, it can be efficiently simulated and deforms consistently.
Furthermore, since we extract small-scale details using subdivision and displacement maps constrained to the surface with texture coordinates, these small-scale details also get consistently deformed.
Crucially, the complex geometry created by subdivision and displacement does not need to be included in the simulation since it can be applied in a post-processing step after solving for the soft-body deformations.
This enables efficient simulations while retaining the pixel-level details extracted through displacement directly on our quad-dominant meshes without requiring extensive mesh cleanup.

\subsection{Offline Level-of-Detail Adjustment}

\begin{figure}
      \centering
      \includegraphics[width=\linewidth]{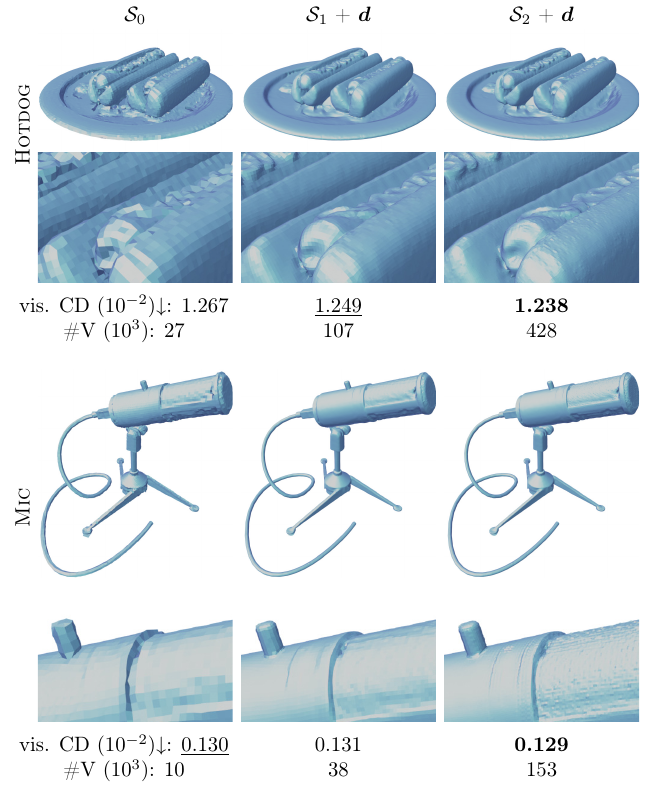}
      \caption{
            Offline Level-of-detail. We show the same extracted mesh of the \textsc{Hotdog} and \textsc{Mic} scenes from the NeRF Synthetic dataset at three levels of details by varying the number of subdivision steps from none $\mathcal{S}_0$ to two $\mathcal{S}_2$.
            For each additional subdivision level, the number of vertices roughly quadruples while much finer details can be represented.
      }
      \label{fig:offline-lod}
\end{figure}

Inspired by production workflows~\cite{burleyDesignEvolutionDisney2018,burleyPtexPerFaceTexture2008}, our method directly enables changing the level of detail of the extracted meshes offline after the reconstruction.
Since the geometric complexity of a scene can considerably slow down production renderers and game engines, background objects in real-world scenes are frequently represented using fewer vertices.
Our method natively supports this workflow by varying the subdivision levels used for displacement.

We reconstruct the \textsc{Hotdog} and \textsc{Mic} objects from the NeRF Synthetic dataset~\cite{mildenhallNeRFRepresentingScenes2020a} as described in Sec.~\ref{sec:view-iterpolation} using two subdivision levels during training.
After the extraction, the same Catmull-Clark subdivision and displacement approach can also be applied in a 3D modeling package, such as Blender~\cite{communityBlender3DModelling2018}, recreating the displaced mesh.
In Fig.~\ref{fig:offline-lod}, we show the same quad-dominant mesh at various subdivision levels with displacement.
The number of vertices exponentially increases with the number of subdivision levels but simultaneously allows for representing more details using displacement.
Since displacement is stored as a high-resolution 2D texture, which can be sampled at arbitrary mesh resolutions, our method enables adaptively changing the level of detail of the extracted mesh as a post-processing step after reconstruction.

\section{Experimental Details}\label{appx:experimental-details}
\subsection{Baselines}

\paragraph{Inverse Rendering for Meshes.}
In the experiments in Sec.~\ref{sec:view-iterpolation}, we compare our method with Nvdiffrec, Nvdiffrecmc, and FlexiCubes, which were all re-trained from their respective available public source code.
However, we do not compare to NeRF-based techniques~\cite{mildenhallNeRFRepresentingScenes2020a,barronMipNeRFMultiscaleRepresentation2021a}, since these reconstruct density fields, not meshes.
Similarly, Neural Surface techniques, such as NeuS and Neuralangelo, can only extract a mesh in a post-processing step, usually with excessive geometry resolution~\cite{liNeuralangeloHighFidelityNeural2023,wangNeuSLearningNeural2021,niemeyerDifferentiableVolumetricRendering2020}.

\paragraph{Mesh reconstruction.}
For the experiments in Sec.~\ref{sec:mesh-reconstruction}, we compare reconstructions from Marching Cubes (MC), DMTet~\cite{shenDeepMarchingTetrahedra2021}, the concurrent work FlexiCubes~\cite{shenFlexibleIsosurfaceExtraction2023} and our method.
Since there did not exist a \textit{differentiable} implementation of MC during this work to the best of our knowledge, we use the forward implementation of kaolin\footnote{\url{https://github.com/NVIDIAGameWorks/kaolin/blob/master/kaolin/ops/conversions/voxelgrid.py}} implementing the method described by Lorensen et al.~\cite{lorensenMarchingCubesHigh1987} and add a custom backward pass of Eq.~\ref{equ:marching-cubes} in PyTorch.
For DMTet and FlexiCubes, we use their respective available source code.

Since the vertex count of the extracted meshes bounds the amount of detail that can be extracted for the reference objects, we match the mesh resolution between all methods and report the average number of vertices over all objects in Tab.~\ref{tab:myles_metrics} and Tab.~\ref{tab:myles_metrics-details}.
However, since each iso-surfacing method extracts a different number of vertices at a fixed voxel grid resolution, we vary the grid resolutions for each method to match the vertex counts.

The dataset collected by Myles et al.~\cite{mylesRobustFieldalignedGlobal2014} contains 116 objects ranging from CAD models to photogrammetry scans.
For evaluation, we use the same subset of 79 watertight and non-skinny objects\footnote{\url{https://github.com/nv-tlabs/FlexiCubes/issues/4}} as FlexiCubes~\cite{shenFlexibleIsosurfaceExtraction2023} provided by the original authors.
We center each mesh such that its centroid is at the coordinate origin and its bounding box is in $[-0.9, 0.9]^3$ following NDC~\cite{chenNeuralDualContouring2022} and scale the voxel grid to unit size $[-1, 1]^3$.

For supervision, we again follow FlexiCubes and render depth and mask images from randomly sampled poses around each object.
Since some reference objects contain internal geometry, we use the SDF loss proposed by FlexiCubes, sampling 1000 random points and supervising the predicted SDF with the reference.

\subsection{Evaluation Metrics}

\paragraph{Inverse Rendering for Meshes.}
We evaluate the visual quality of the surface reconstructions by comparing the Peak Signal to Noise Ratio (PSNR), Structural Similarity Index Measure (SSIM), and Learned Perceptual Image Patch Similarity (LPIPS) as implemented by TorchMetrics~\cite{Nicki_Skafte_Detlefsen_and_Jiri_Borovec_and_Justus_Schock_and_Ananya_Harsh_and_Teddy_Koker_and_Luca_Di_Liello_and_Daniel_Stancl_and_Changsheng_Quan_and_Maxim_Grechkin_and_William_Falcon_TorchMetrics_-_Measuring_2022} on the 200 test images for each scene in the NeRF Synthetic dataset~\cite{mildenhallNeRFRepresentingScenes2020a}.
We report per-scene view interpolation metrics in Tab.~\ref{tab:nerf_synthetic_view_interpolation-details} and show examples in Fig.~\ref{fig:nerf_synthetic_qualitative_detials}.

\paragraph{Mesh reconstruction.}
As the key focus of our method is extracting high-quality meshes, we compare the extracted meshes in terms of extrinsic (accuracy of the reconstruction) and intrinsic (mesh quality) metrics:
We report the following commonly used extrinsic metrics:
\begin{itemize}
      \item visible Chamfer Distance (vis.~CD):
            This metric measures the distance between two point clouds by searching for nearest neighbors.
            We measure the visible CD shown in Tab.~\ref{tab:nerf_synthetic_view_interpolation} and Tab.~\ref{tab:nerf_synthetic_chamfer_scores} between the predicted and ground meshes by scaling each mesh to fit the $[-10, 10]^3$ bounding box~\cite{fanPointSetGeneration2017} and sampling $2.5 \cdot 10^6$ points on the triangles visible in at least one test view following Nvdiffrec~\cite{munkbergExtractingTriangular3D2022} and FlexiCubes~\cite{shenFlexibleIsosurfaceExtraction2023}.
            The visible CD is computed as the mean symmetric squared $L_2$ distance between the two.
      \item Chamfer distance (CD):
            In Tab.~\ref{tab:myles_metrics} and Tab.~\ref{tab:myles_metrics-details}, we report a second Chamfer Distance, distinct from the previously described visible CD to report consistent results with related work~\cite{shenFlexibleIsosurfaceExtraction2023, chenNeuralDualContouring2022}.
            Therefore, the numbers between both Chamfer Distances are not directly comparable due to different scaling of the objects.
            For CD, sample $10^5$ points on all mesh faces and compute the mean symmetric squared $L_2$ distance between the point clouds.
      \item F-score (F1):
            Following NDC~\cite{chenNeuralDualContouring2022}, we compute precision and recall on the same point clouds as in the CD computation above.
            We define a point as a \textit{true positive} if the distance of a point on the predicted mesh is close enough to one on the ground truth mesh (threshold = 0.005), else it is a \textit{false positive}.
            If a ground truth point is close enough to a predicted one (threshold = 0.005), it is defined as a \textit{true positive}, otherwise a \textit{false negative}.
            The F-Score is then the harmonic mean of precision and recall.
            We use the publicly available implementation of NDC to compute these metrics\footnote{\url{https://github.com/czq142857/NDC}}.
\end{itemize}

Since our method focuses on extracting meshes with high topological quality, we also evaluate the intrinsic quality of our meshes using the following metrics:

\begin{itemize}
      \item Minimal and maximal face angle:
            We compute the angle distributions in Fig.~\ref{fig:myles_face_angles} by computing the respective angles per face for each method.
      \item Radius Ratio (RR) and Aspect Ratio (AR):
            Both metrics measure the distortion of faces from an ideal isometric quad or triangle face, where lower is better.
            We follow the definition of PyVista~\cite{sullivan2019pyvista} to compute both metrics for all faces.
            In Tab.~\ref{tab:myles_metrics}, Tab.~\ref{tab:myles_metrics-details}, and Fig.~\ref{fig:myles_face_angles}, we report the outlier percentage of each metric, where all faces with values greater than four are commonly considered outliers~\cite{shenFlexibleIsosurfaceExtraction2023}.
\end{itemize}

\section{Additional Results}\label{appx:additional-results}

\subsection{Per-scene Results}

\paragraph{Inverse Rendering for Meshes.}
In Tab.~\ref{tab:nerf_synthetic_view_interpolation-details} we provide per-scene breakdowns of the view interpolation results we report in Sec.~\ref{sec:view-iterpolation} and visually show the reconstructions in Fig.~\ref{fig:nerf_synthetic_qualitative_detials}.
We consistently observe on-par results with Nvdiffrec and FlexiCubes for all scenes except \textsc{Ficus}, where our method struggles to reconstruct the individual leaves in the training images and instead predicts a single larger blob.
We attribute this failure to recover high-frequency geometry due to our method using an MLP to represent the SDF instead of a randomly initialized per-vertex SDF as used by all related works.
We initialize the SDF with a sphere and learn the object's shape by continuously deforming this sphere.
This provides a continuous surface throughout the optimization, which is required for our re-meshing formulation, as it rearranges the edges of the Marching Cubes (MC) mesh to form quad faces.
However, this comes at the cost of the MLP SDF getting stuck in local minima, especially in concave regions, and having difficulty in reconstructing disconnected geometry.

In Tab.~\ref{tab:nerf_synthetic_chamfer_scores}, we provide a per-scene breakdown of the visible Chamfer distances shown in Sec.~\ref{sec:view-iterpolation}.
Here, we see the advantage of using subdivision and displacement to recover small details.
Our method extracts more accurate meshes than all baselines across scenes except on \textsc{Ficus} and \textsc{Ship}, which are challenging due to the mentioned limitations of the MLP SDF and limited shading model~\cite{munkbergExtractingTriangular3D2022} respectively.
Still, on average, our method offers state-of-the-art geometric accuracy on the quad mesh with an even more significant improvement when using displacement.

\begin{table}
      \centering
      \resizebox{\linewidth}{!}{{
\setlength{\tabcolsep}{4pt}
\begin{tabular}{l|ccccccccc}%
    \multicolumn{10}{c}{PSNR (dB) \textuparrow}                          \\
     & Chair & Drums & Ficus & Hotdog & Lego & Mats. & Mic & Ship & Avg. \\
    \hline
    \vspace*{-0.3cm}
    \begin{filecontents*}{data/nerf_synthetic_view_interpolation_psnr_hl.csv}
Scene,chair,drums,ficus,hotdog,lego,materials,mic,ship,Avg
Nvdiffrec,\underline{31.98},\underline{24.56},\underline{30.66},\underline{33.06},\underline{29.03},26.56,\textbf{30.71},\underline{25.95},\textbf{29.06}
Nvdiffrecmc,28.93,23.02,25.54,30.64,26.41,25.58,28.93,23.42,26.56
FlexiCubes,\textbf{32.02},\textbf{24.67},\textbf{31.16},\textbf{33.24},\textbf{29.99},\textbf{27.28},27.26,\textbf{26.02},\underline{28.95}
Our,30.95,24.40,25.56,32.63,28.30,\underline{26.62},\underline{30.07},25.15,27.96
\end{filecontents*}
\csvreader[head to column names,
    ]{data/nerf_synthetic_view_interpolation_psnr_hl.csv}{}%
    {                                                                    \\ \Scene & \chair & \drums & \ficus & \hotdog & \lego & \materials & \mic & \ship & \Avg}
\end{tabular}
}
}

      \vspace{5pt}

      \resizebox{\linewidth}{!}{{
\setlength{\tabcolsep}{4pt}
\begin{tabular}{l|ccccccccc}%
    \multicolumn{10}{c}{SSIM \textuparrow}                                 \\
     & Chair & Drums & Ficus & Hotdog & Lego & Mats. & Mic & Ship & Avg. \\
    \hline
    \vspace*{-0.3cm}
    \begin{filecontents*}{data/nerf_synthetic_view_interpolation_ssim_hl.csv}
Scene,chair,drums,ficus,hotdog,lego,materials,mic,ship,Avg
Nvdiffrec,\underline{0.969},0.921,\underline{0.969},\underline{0.972},\underline{0.946},0.931,\textbf{0.976},\textbf{0.827},\textbf{0.939}
Nvdiffrecmc,0.946,0.905,0.938,0.944,0.912,0.910,0.962,0.786,0.913
FlexiCubes,\textbf{0.970},\textbf{0.923},\textbf{0.971},\textbf{0.973},\textbf{0.953},\textbf{0.940},0.936,\underline{0.822},\underline{0.936}
Our,0.963,\underline{0.922},0.947,0.969,0.941,\underline{0.938},\underline{0.974},0.812,0.933
\end{filecontents*}
\csvreader[head to column names,
    ]{data/nerf_synthetic_view_interpolation_ssim_hl.csv}{}%
    {                                                                    \\ \Scene & \chair & \drums & \ficus & \hotdog & \lego & \materials & \mic & \ship & \Avg}
\end{tabular}
}
}

      \vspace{5pt}

      \resizebox{\linewidth}{!}{{
\setlength{\tabcolsep}{4pt}
\begin{tabular}{l|ccccccccc}%
    \multicolumn{10}{c}{LPIPS \textdownarrow}                              \\
     & Chair & Drums & Ficus & Hotdog & Lego & Mats. & Mic & Ship & Avg. \\
    \hline%
    \vspace*{-0.3cm}
    \begin{filecontents*}{data/nerf_synthetic_view_interpolation_lpips_hl.csv}
Scene,chair,drums,ficus,hotdog,lego,materials,mic,ship,Avg
Nvdiffrec,\underline{0.043},0.090,\underline{0.047},0.062,\underline{0.062},0.088,\textbf{0.040},\textbf{0.192},\textbf{0.078}
Nvdiffrecmc,0.075,0.111,0.077,0.111,0.108,0.110,0.062,0.263,0.115
FlexiCubes,\textbf{0.041},\underline{0.089},\textbf{0.046},\textbf{0.059},\textbf{0.056},\textbf{0.079},0.087,\underline{0.202},\underline{0.082}
Our,0.047,\textbf{0.088},0.070,\underline{0.061},0.067,\underline{0.083},\underline{0.040},0.209,0.083
\end{filecontents*}
\csvreader[head to column names,
    ]{data/nerf_synthetic_view_interpolation_lpips_hl.csv}{}%
    {                                                                    \\ \Scene & \chair & \drums & \ficus & \hotdog & \lego & \materials & \mic & \ship & \Avg}
\end{tabular}
}
}
      \caption{
            View interpolation. Image quality metrics on all 200 test images in the NeRF Synthetic dataset.
            Results for Nvdiffrec~\cite{munkbergExtractingTriangular3D2022}, Nvdiffrecmc~\cite{hasselgrenShapeLightMaterial2022} and FlexiCubes~\cite{shenDeepMarchingTetrahedra2021} are computed by running the respective public source code.
      }
      \label{tab:nerf_synthetic_view_interpolation-details}
\end{table}

\begin{table}
      \centering
      \resizebox{\linewidth}{!}{{
\setlength{\tabcolsep}{4pt}
\begin{tabular}{l|ccccccccc}%
    vis. CD\textdownarrow ($10^{-2}$) & Chair & Drums & Ficus & Hotdog & Lego & Mats. & Mic & Ship & Avg. \\
    \hline
    \vspace*{-0.3cm}
    \begin{filecontents*}{data/nerf_synthetic_visible_chamfer_scores_hl.csv}
Scene , chair , drums , ficus , hotdog , lego , materials , mic , ship , avg 
Nvdiffrec , 2.95 , 1.95 , \underline{0.64} , 2.36 , 2.60 , 0.59 , \underline{0.12} , 50.88 , 7.76 
Nvdiffrecmc , 2.75 , 2.05 , 1.80 , 2.09 , 4.54 , \textbf{0.33} , 0.14 , 30.04 , 5.47 
FlexiCubes , 7.79 , 2.04 , \textbf{0.11} , 2.31 , 1.60 , 0.40 , \textbf{0.11} , \textbf{11.76} , 3.26 
Our Quad , \underline{1.97} , \underline{0.70} , 4.64 , \underline{1.27} , \textbf{1.25} , \underline{0.37} , 0.13 , \underline{15.42} , \underline{3.22} 
Our Disp. , \textbf{1.86} , \textbf{0.64} , 2.68 , \textbf{1.24} , \underline{1.32} , 0.38 , 0.13 , 15.47 , \textbf{2.96} 
\end{filecontents*}
\csvreader[head to column names,
    ]{data/nerf_synthetic_visible_chamfer_scores_hl.csv}{}%
    {                                                             \\ \Scene & \chair & \drums & \ficus & \hotdog & \lego & \materials & \mic & \ship & \avg}
\end{tabular}
}
}

      \vspace{5pt}

      \resizebox{\linewidth}{!}{{
\setlength{\tabcolsep}{4pt}
\begin{tabular}{l|ccccccccc}%
    \#V \textdownarrow ($10^3$) & Chair & Drums & Ficus & Hotdog & Lego & Mats. & Mic & Ship & Avg. \\
    \hline%
    \vspace*{-0.3cm}
    \begin{filecontents*}{data/nerf_synthetic_vertex_counts_hl.csv}
Scene , chair , drums , ficus , hotdog , lego , materials , mic , ship , avg 
Nvdiffrec , 50 , 33 , \textbf{19} , \underline{28} , 57 , 32 , \underline{11} , \underline{92} , \underline{40} 
Nvdiffrecmc , 50 , \textbf{30} , \underline{20} , 29 , \textbf{53} , \underline{27} , 11 , 113 , 42 
FlexiCubes , \underline{49} , 52 , 28 , 34 , 82 , 53 , 17 , 101 , 52 
Our Quad , \textbf{33} , \underline{30} , 26 , \textbf{27} , \underline{55} , \textbf{23} , \textbf{10} , \textbf{56} , \textbf{32} 
Our Disp. , 530 , 484 , 398 , 428 , 886 , 361 , 153 , 888 , 516 
\end{filecontents*}
\csvreader[head to column names,
    ]{data/nerf_synthetic_vertex_counts_hl.csv}{}%
    {                                                             \\ \Scene & \chair & \drums & \ficus & \hotdog & \lego & \materials & \mic & \ship & \avg}
\end{tabular}
}
}
      \caption{
            Geometric quality by Chamfer scores and vertex counts on the NeRF synthetic dataset.
            Results for Nvdiffrec are re-run based on publicly available code.
            Note that our method can primarily reconstruct opaque geometry larger than the re-meshing edge length $s$, causing our method to under-perform on the \textsc{Ficus} scene due to the small-scale leaf geometry present.
      }
      \label{tab:nerf_synthetic_chamfer_scores}
\end{table}

\begin{figure*}
      \centering
      \includegraphics[height=0.92\textheight]{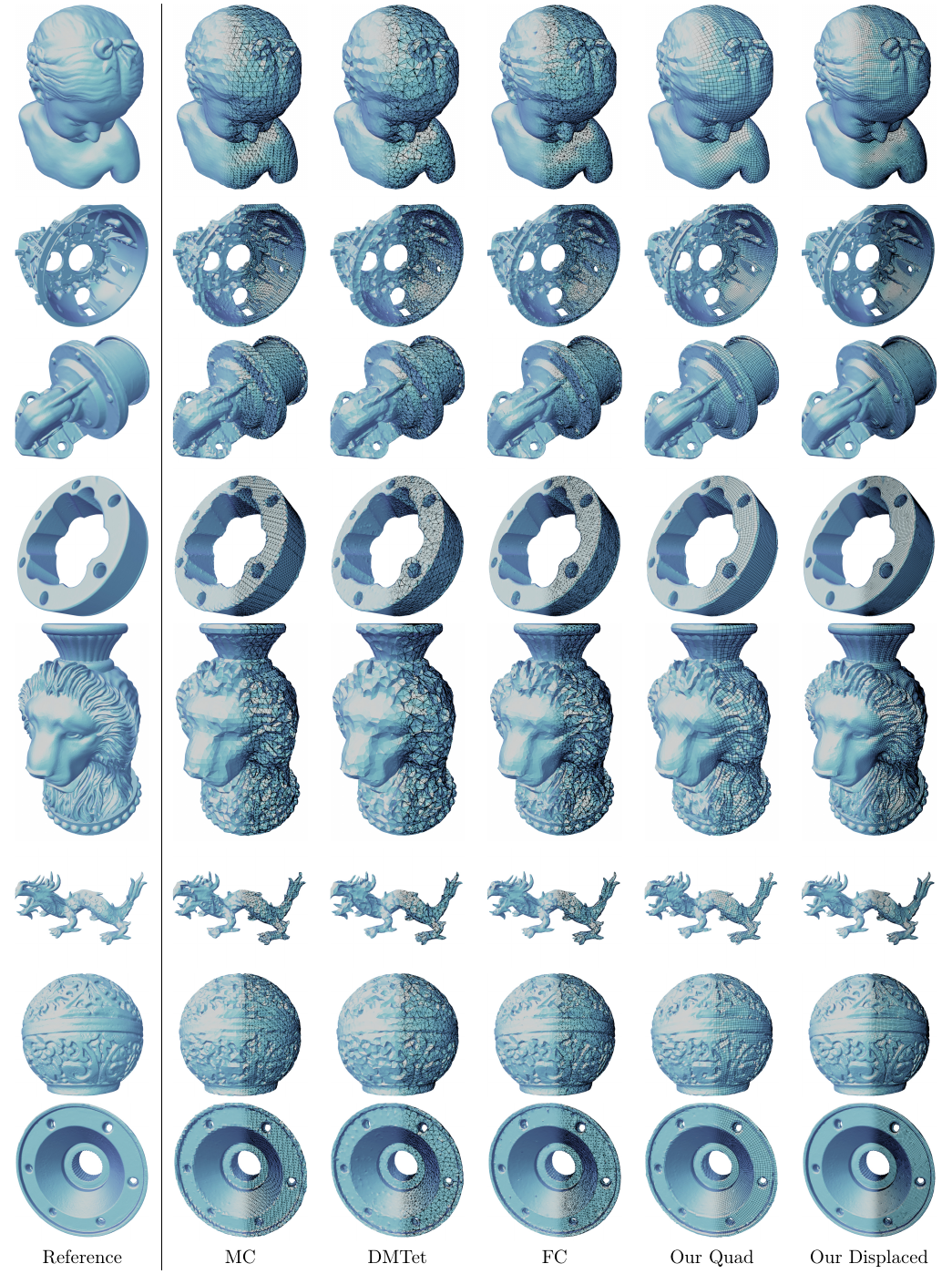}
      \caption{
            Visual comparison of different mesh extraction techniques.
            Our displaced and quad-dominant meshes, Marching Cubes (MC), and DMTet~\cite{shenDeepMarchingTetrahedra2021} are generated by directly supervising predicted geometry with depth and mask losses on the ground truth.
            Our quad-dominant meshes show clear alignment of the quad faces to surface features and extraction of details visible in the displaced surfaces.
      }
      \label{fig:myles_details}
\end{figure*}

\paragraph{Mesh reconstruction.}
In Tab.~\ref{tab:myles_metrics-details}, we supplement the evaluation in Sec.~\ref{sec:mesh-reconstruction} by additionally comparing across mesh resolutions.
In Fig.~\ref{fig:myles_details}, we show additional qualitative comparisons.
We see a similar pattern across scales where our quad mesh consistently improves on MC and DMTet regarding reconstruction accuracy but is slightly behind FlexiCubes.
However, when adding a single level of subdivision with displacement, our method reconstructs the objects more accurately than all baselines.

The representational power of displacement is shown by our results at the lowest resolution (Our Disp.), equivalent to $32^3$ in terms of number of vertices, which gives lower CD than either MC or DMTet at $64^3$ and $80^3$ voxel resolution respectively and is only slightly less accurate than FlexiCubes.
This shows that our quad-dominant geometry with displacement extracts significantly more accurate geometry than either related work.

Regarding intrinsic metrics, our quad-dominant meshes use more regular faces and almost eliminate outliers in Aspect Ratio (AR) and Radius Ratio (RR) across scales.
Similar to the results shown in Tab.~\ref{tab:myles_metrics-details}, the displaced mesh (Our Disp.) introduces slightly more irregular faces due to displacing the subdivided geometry.

\begin{table}
      \centering
      \resizebox{\linewidth}{!}{
            \begin{tabular}{l|ccccccc}%
    $32^3$ & $G$ & CD($10^{-5}$)\textdownarrow & F1\textuparrow & AR\textgreater 4(\%)\textdownarrow & RR\textgreater 4(\%)\textdownarrow & \#V($10^3$)   \\
    \hline
    \vspace*{-0.3cm}
    \begin{filecontents*}{data/myles_metric_table_32.csv}
scene,chamfer1,chamfer2,recall,precision,f1,echamfer1,echamfer2,erecall,eprecision,ef1,aspectRatio,radiusRatio,minAngle,faces,tris,vertices,meanEdgeLength,grid
MC,0.01,10.49,0.53,0.52,0.52,0.12,2.71,0.08,0.06,0.12,12.15,12.08,12.30,5.25,5.25,2.62,6.38,32
DMTet,0.01,9.08,0.57,0.58,0.58,0.11,2.98,0.16,0.14,0.20,14.37,14.04,14.73,5.47,5.47,2.76,5.84,40
FlexiCubes,0.01,\underline{6.52},0.65,0.65,\underline{0.65},0.10,4.11,0.27,0.20,0.28,8.16,9.71,7.19,6.09,6.09,3.08,5.45,32
Our Quad,0.01,8.02,0.57,0.56,0.56,0.12,3.45,0.12,0.09,0.15,\textbf{0.00},\textbf{0.38},0.00,2.58,5.23,2.62,5.20,55
Our Disp.,0.01,\textbf{5.00},0.69,0.69,\textbf{0.69},0.04,1.13,0.32,0.31,0.38,\underline{0.55},\underline{2.84},0.24,10.42,20.78,10.42,2.59,55
\end{filecontents*}
\csvreader[head to column names]{data/myles_metric_table_32.csv}{3=\chamfer, 6=\fone, 8=\echamfer, 11=\efone}%
    {                                                                                                                                                        \\
    \scene & \grid  & \chamfer                    & \fone          & \aspectRatio                       & \radiusRatio                       & \vertices   }
\end{tabular}

      }
      \resizebox{\linewidth}{!}{
            \begin{tabular}{l|ccccccc}%
    $64^3$ & $G$ & CD($10^{-5}$)\textdownarrow & F1\textuparrow & AR\textgreater 4(\%)\textdownarrow & RR\textgreater 4(\%)\textdownarrow & \#V($10^3$) \\
    \hline
    \vspace*{-0.3cm}
    \csvreader[head to column names]{data/myles_metric_table.csv}{3=\chamfer, 6=\fone, 8=\echamfer, 11=\efone}%
    {                                                                                                                                                        \\
    \scene & \grid & \chamfer & \fone                       & \aspectRatio   & \radiusRatio                       & \vertices   }
\end{tabular}

      }
      \caption{Mesh reconstruction. Quantitative results on the selected four Myles~\cite{mylesRobustFieldalignedGlobal2014} objects.
            We report the following metrics:
            G: Voxel grid resolution,
            CD: Chamfer Distance,
            F1: F1 Score,
            AR: face Aspect Ratio,
            RR: face Radius Ratio,
            \#V: Number of vertices.
      }
      \label{tab:myles_metrics-details}
\end{table}

\subsection{Real-world Results}
\begin{figure*}
      \centering
      \includegraphics[width=0.9\linewidth]{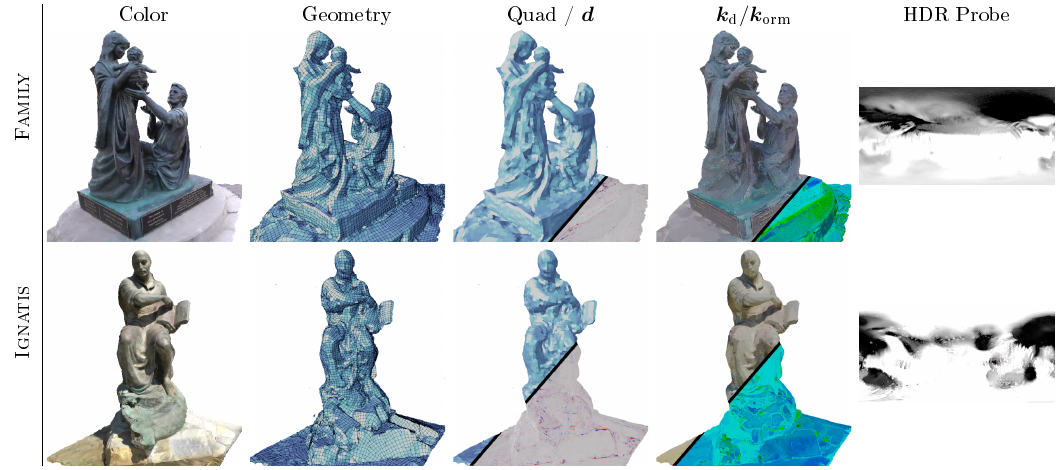}
      \caption{
            Reconstruction on two scenes from the Tanks and Temples dataset~\cite{knapitschTanksTemplesBenchmarking2017}. We show large-scale scenes with extracted quad-dominant geometry, displacement, materials, and lighting.
      }
      \label{fig:tat_qualitative}
\end{figure*}
Due to space constraints, we could not show further results on real-world scenes from the Tanks and Temples dataset~\cite{knapitschTanksTemplesBenchmarking2017}.
We have qualitative results in Fig.~\ref{fig:tat_qualitative}, showing that our method can also extract high-quality meshes from large-scale real-world objects.

\section{Implementation}\label{appx:implementation}
We trained our method on either a single NVIDIA A6000 48GB in Sec.~\ref{sec:view-iterpolation} or a single NVIDIA RTX 4090 GPU 24GB for Sec~\ref{sec:mesh-reconstruction}.
Each scene in Sec.~\ref{sec:view-iterpolation} can be reconstructed in a few hours with meaningful results in the first few steps, as shown in the supplemental video.
Our method gives meaningful results within the first minutes ($\approx$300 steps, see suppl.~video)
In Sec.~\ref{sec:view-iterpolation} a run to convergence (6k steps) for a single object takes 14.5h.
In Sec.~\ref{sec:mesh-reconstruction} each object takes 19 min in total (1k steps), with the difference mainly due to different voxel resolutions ($110^3$ vs.~$181^3$) and number of steps detailed in Sec.~\ref{appx:optimization}.

\paragraph{Re-meshing size.} For quad-dominant re-meshing, we choose the minimal quad size $s$ possible at  $s = \sqrt{2} \frac{D}{G - 1}$, where $D$ is the size of the bounding box and $G$ is the voxel grid resolution used by Marching Cubes (MC).
This choice comes at the cost of slightly worse re-meshing quality than InstantMeshes~\cite{jakobInstantFieldalignedMeshes2015}, who choose a larger re-meshing size but improves coupling of the MC mesh to the quad-dominant one.
This choice also results in the maximal quad-dominant mesh resolution at a fixed voxel grid resolution, allowing us to extract the maximum detail possible.

\paragraph{Triangulation.} Since we use Nvdiffrast~\cite{laineModularPrimitivesHighPerformance2020} for differentiable rasterization, our method needs to convert the quad-dominant mesh to a triangle mesh for rendering.
There are two possible ways to split a quad face into two triangles, and the chosen split direction can significantly impact the surface location, particularly at low geometry resolutions.
Hence, we derived an adaptive triangulation rule:
For each possible split direction we choose the one that best aligns with the orientation field at the center of each face.

\subsection{Optimization}\label{appx:optimization}
\begin{figure}
      \begin{subfigure}{0.49\linewidth}
            \includegraphics[width=\linewidth]{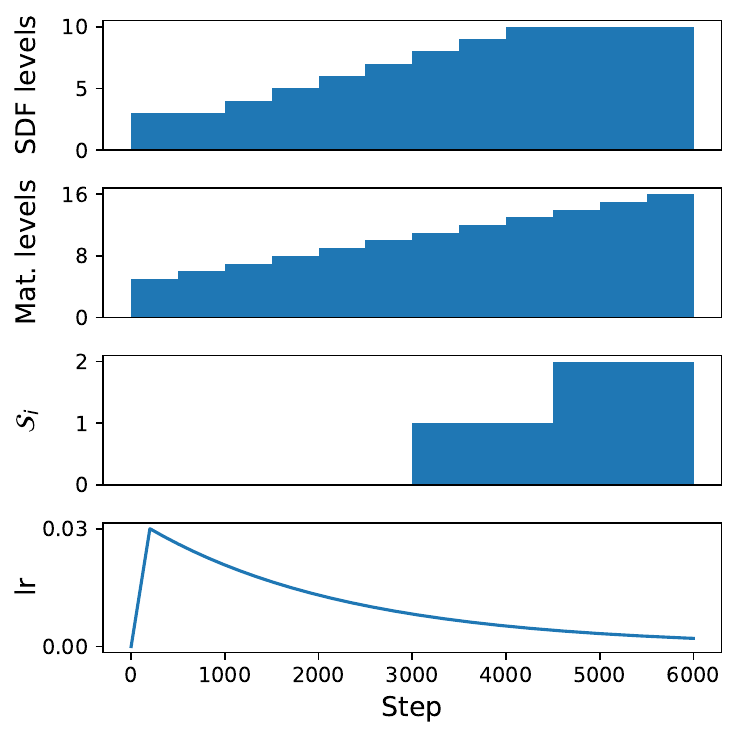}
            \caption{View interpolation}
      \end{subfigure}%
      \hfill%
      \begin{subfigure}{0.49\linewidth}
            \includegraphics[width=\linewidth]{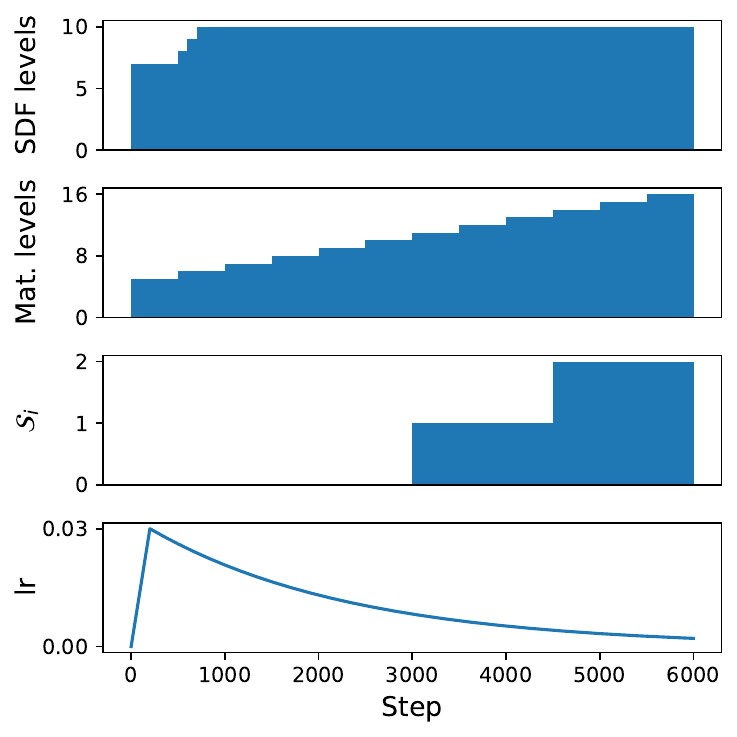}
            \caption{View interpolation on \textsc{Ficus}}
      \end{subfigure}
      \begin{subfigure}{\linewidth}
            \includegraphics[width=\linewidth]{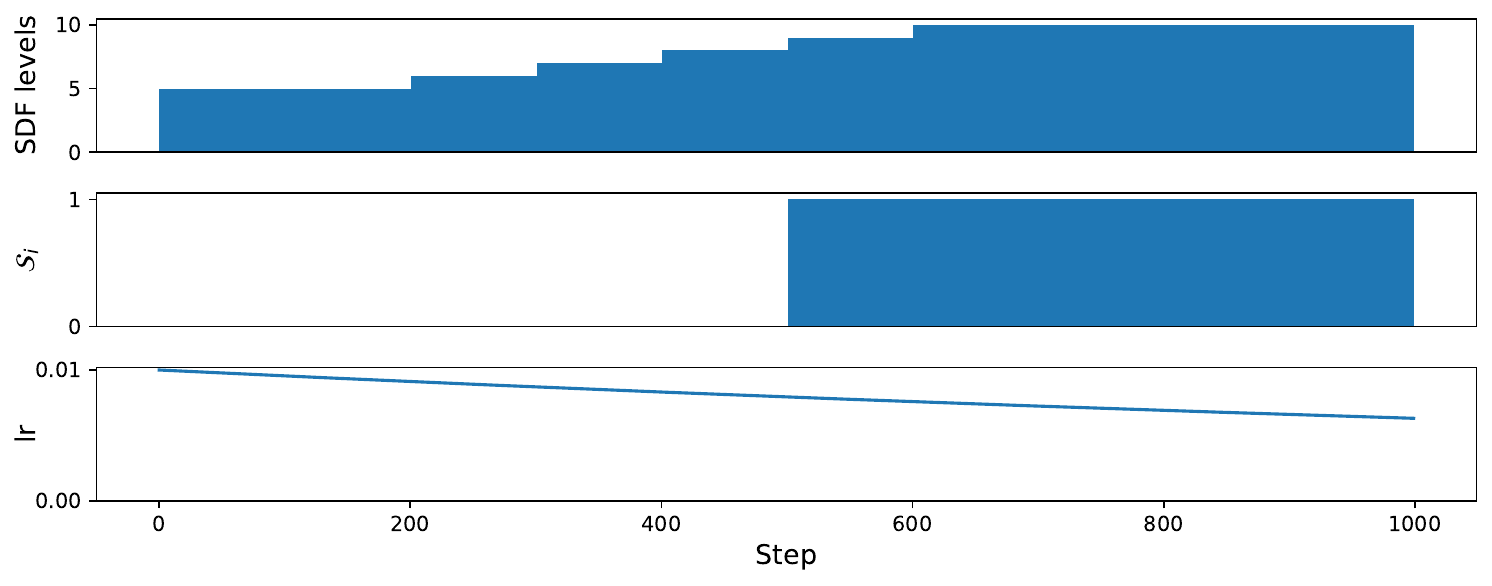}
            \caption{Mesh reconstruction}
      \end{subfigure}
      \caption{
            Training schedules for the View interpolation and Mesh reconstruction experiments in Sec.~\ref{sec:view-iterpolation} and Sec.~\ref{sec:mesh-reconstruction} respectively.
      }
      \label{fig:myles_training_schedule}
\end{figure}

\paragraph{Inverse Rendering for Meshes.}
Our method uses an MLP SDF as described in Sec.~\ref{sec:ablation} instead of a per-voxel SDF.
To regularize the training of the SDF, we progressively enable encoding levels for both the SDF and materials.
Specifically, we initialize training the SDF using five hash encoding levels for 1000 steps and enable an additional level every 500 steps until all ten levels are enabled.
Similarly, we initially enable three levels for the material encoding and enable an additional level every 500 steps until 16 levels are reached.
We only apply subdivision and displacement after 3000 steps once the overall shape has converged, and we enable another level every 1500 steps until two levels are reached.
This schedule is visualized in Fig.~\ref{fig:myles_training_schedule} (a).
The same configuration is used for all scenes, except the \textsc{Ficus}, where we saw improved results by enabling more SDF hash levels earlier, as shown in Fig.~\ref{fig:myles_training_schedule} (b).
In total, we optimize each scene for 6000 steps.

Experimentally, we found that applying subdivision on the quad-dominant mesh during the entire optimization process resulted in worse convergence across scenes, as the surface optimization would fail to recover concave regions in the objects as described in Sec.~\ref{sec:implementation}.
By directly rendering the un-subdivided mesh $\mathcal{S}_0$ and enabling subdivision after 3000 steps and the final level $\mathcal{S}_2$ after 1500 further steps.

Following Nvdiffrec, we warm up the optimization by linearly increasing the learning rate to 0.03 over 200 steps and then exponentially decaying it over 5000 steps to 0.003 as visualized in Fig.~\ref{fig:myles_training_schedule}.

\paragraph{Mesh reconstruction.}
We use a hash-encoded MLP SDF described in Sec.~\ref{sec:approach} with progressively increasing hash encoding depth starting at five levels for the first 200 steps and then enabling another level every 100 steps until the maximum of ten levels is reached.
In total, we run shape optimization for 1000 steps with a learning rate of 0.01 for each method.
When displacement is used, we train the reconstruction for 500 steps without it and enable one level of subdivision and displacement for the last 500 steps.
We visualize this training schedule in Fig.~\ref{fig:myles_training_schedule} (c).

\subsection{Losses}
To supervise our method, we follow a similar approach to Nvdiffrec~\cite{munkbergExtractingTriangular3D2022} and mainly use an image and mask loss to train our pipeline and use similar losses throughout this work.
In this section, we provide details for each loss.

\paragraph{Image loss.}
Since colors are represented in linear space in our physically-based shading pipeline, a loss function robust to unbounded radiance values is required.
Therefore, we tone map the rendered images $I_\theta$ using a logarithmic mapping and the sRGB transfer function $\Gamma(x)$~\cite{stokesStandardDefaultColor1996} before comparing it to the ground-truth images $I_\text{gt}$.
After tone-mapping each image, we compute the coverage and texture loss, following Nvdiffrec~\cite{munkbergExtractingTriangular3D2022}:
\begin{equation}
      \begin{split}
            \Gamma(x) &= \begin{cases}
                  12.92x               & x \leq 0.0031308 \\
                  (1 + a)x^{1/2.4} - a & x > 0.0031308    \\
            \end{cases} \\
            C(x) &=\Gamma(\log(1 + x)) \\
            \mathcal{L}_\text{tex} &=  \|
            I_\text{gt}^\text{a} \left(
            C(I_\text{gt}^\text{a} I_\theta^\text{rgb}) -
            C(I_\text{gt}^\text{a} I_\text{gt}^\text{rgb})
            \right) \|_1 \\
            \mathcal{L}_\text{mask} &= \frac{1}{|I_\text{gt}|} \| I_\theta^\text{a} - I_\text{gt}^\text{a} \|^2_2
      \end{split}
\end{equation}
To separate the texture and coverage losses, we denote the color channels of the rendered and ground-truth image respectively, by $I_\theta^\text{rgb}, I_\text{gt}^\text{rgb}$ with their associated alpha channels $I_\theta^\text{a}, I_\text{gt}^\text{a}$.

\paragraph{Light regularizer.} Since real-world datasets contain mostly neutral white lighting, we follow Nvdiffrec~\cite{munkbergExtractingTriangular3D2022} and NeRFactor~\cite{zhangNeRFactorNeuralFactorization2021} and regularize the lighting towards white:
\begin{equation}
      \mathcal{L}_\text{light} = \frac{1}{3} \sum_{i=1}^3 |\bar{c_i} - c_i|
\end{equation}
Where $c_i, \bar{c_i}$ are the RGB channel intensities of the light cube map and average channel intensity, respectively.

\paragraph{Occlusion regularizer.} As the shading model Nvdiffrec uses does not support shadows, they modulate the outgoing radiance by an occlusion mask stored in the first channel of the $\korm$ map.
Since this effect is not physically accurate, it is regularized to be small.
\begin{equation}
      \mathcal{L}_\text{occ} = \frac{1}{|\korm|} \| \korm^\text{o} \| ^2
\end{equation}

\paragraph{Material regularizer.} Similar to NeRFactor~\cite{zhangNeRFactorNeuralFactorization2021}, Nvdiffrec regularizes the predicted Albedo to be as smooth as possible by enforcing the albedo at a surface location $\mathbf{x}_\text{surf}$ to be similar at over small perturbations $\epsilon \sim \mathcal{N}(0, \sigma I)$:
\begin{equation}
      \mathcal{L}_\text{mat} = \sum_{\mathbf{x}_\text{surf}} | \kd(\mathbf{x}_\text{surf}) - \kd(\mathbf{x}_\text{surf} + \epsilon) |
\end{equation}
Different from Nvdiffrec, during second stage optimization, we perform albedo regularization using perturbations $\epsilon$ in image space, unlike Nvdiffrec, which does so in uv-space.
This difference is particularly pronounced when the automatic uv-unwrapping of the first stage mesh contains many disconnected uv-islands, on the boundary of which adjacent faces on the mesh might not be adjacent in uv-space.

\paragraph{Laplacian regularizer.} In the second stage, when the topology is fixed, a Laplacian regularizer is used to regularize vertex movements.
Given the uniformly weighted vertex differential $\delta_i = \vbf_i - \frac{1}{|\mathcal{N}(i)|} \sum_{j \in \mathcal{N}(i)} \vbf_j$, where $\mathcal{N}(i)$ are the 1-ring neighbors of vertex $\vbf_i$, Nvdiffrec use the following regularizer:
\begin{equation}
      \mathcal{L}_\delta = \frac{1}{n} \sum_{i=1}^n \| \delta_i - \delta_i' \|^2_2
\end{equation}
Where $\delta_i, \delta_i'$ are the Laplacians of the vertex $\vbf_i$ in the currently optimized mesh, and the fixed input mesh (output from the first stage), respectively.

\paragraph{Displacement regularizer.} To encourage the overall surface shape to be represented using the quad-dominant mesh and only represent small shading details too small for the quad-dominant mesh as displacement, we regularize the displacement magnitude:
\begin{equation}
      \mathcal{L}_\text{disp} = \frac{1}{|\mathcal{S}_l|}  \sum_{\vbf \in \mathcal{S}_l} \| \mathbf{d}(\vbf) \|_1
\end{equation}

\paragraph{Op loss.}
For self-learning the orientation field,
he wrapped version of the von-Mises distribution introduced in Sec.~\ref{subsec:op-self-learning} can be efficiently computed by applying the double angle formula repeatedly ($\cos (2x) = 2 \cos^2(x) - 1$):
\begin{equation}
      \begin{split}
            \mathcal{L}_\obf(\hat{\obf}, \obf)
            & = 1 - \exp( \cos(4\theta) - 1 )                           \\
            & = 1 - \exp( 8 (\cos^4\theta - \cos^2 \theta ))
      \end{split}
\end{equation}
Given two unit vectors $\textbf{a}, \textbf{b}$, the equivalence $\cos\theta = \dotprod{\textbf{a}}{\textbf{b}}$ allows for efficiently computing the powers of $\cos\theta$ in the above equation.

\paragraph{Inverse Rendering losses.}
For the inverse rendering experiments in Sec.~\ref{sec:mesh-reconstruction}, we follow Nvdiffrec and run the optimization for two stages:
In both stages, we optimize for an accurate reconstruction of the training images using the following losses:
\begin{equation}
      \begin{split}
            \mathcal{L}_\text{recon} =
            &\lambda_\text{mask} \mathcal{L}_\text{mask} +
            \lambda_\text{tex} \mathcal{L}_\text{tex} +
            \lambda_\text{light} \mathcal{L}_\text{light} + \\
            &\lambda_\text{occ} \mathcal{L}_\text{occ} +
            \lambda_\text{mat} \mathcal{L}_\text{mat} +
            \lambda_\text{disp} \mathcal{L}_\text{disp}
      \end{split}
\end{equation}
Weights for all losses are given in Tab.~\ref{tab:loss-weights}.
In the first stage, we optimize the shape, topology, materials, and lighting using the reconstruction loss combined with our orientation and position loss:
\begin{equation}
      \mathcal{L}_\text{first} =
      \mathcal{L}_\text{recon} + \lambda_\text{op} \mathcal{L}_\text{op}
\end{equation}
Once the reconstruction has converged, we freeze the topology, reparametrize the model to use 2D textures to represent materials instead of the material MLP, and continue optimizing in a second stage to remove texture seams:
\begin{equation}
      \mathcal{L}_\text{second} = \mathcal{L}_\text{recon}  + \lambda_\delta \mathcal{L}_\delta
\end{equation}

\paragraph{Eikonal Loss.} To enforce that the MLP SDF is a valid distance, we use an eikonal loss, regularizing the gradient magnitude towards 1.
This enforces the SDF to satisfy the eikonal equation $\|\nabla s(\xbf) \| = 1$ almost everywhere:
\begin{equation}
      \mathcal{L}_\text{eik} = \frac{1}{N} \sum_{i=1}^N (\| \nabla s(\xbf_i) \|_2 - 1)^2
\end{equation}

\begin{table}
      \centering
      \begin{tabular}{ll@{\hspace{2cm}}ll}
    $\lambda_\text{mask}$  & $1$               & $\lambda_\text{tex}$  & $1$               \\
    $\lambda_\text{light}$ & $5 \cdot 10^{-4}$ & $\lambda_\text{occ}$  & $10^{-3}$         \\
    $\lambda_\text{mat}$   & $3 \cdot 10^{-2}$ & $\lambda_\text{disp}$ & $5 \cdot 10^{-3}$ \\
    $\lambda_\text{op}$    & $10^{-2}$         & $\lambda_\delta$      & $3 \cdot 10^4$    \\
    $\lambda_\text{depth}$ & $10$              & $\lambda_M$ & $1$               \\
    $\lambda_\text{eik}$   & $1$               & $\lambda_\text{sdf}$  & $2 \cdot 10^{3}$  \\
\end{tabular}

      \caption{Loss weights.}
      \label{tab:loss-weights}
\end{table}

\paragraph{Mesh reconstruction losses.}
For the mesh reconstruction experiments in Sec.~\ref{sec:mesh-reconstruction}, we eliminate potential inconsistencies when using images for reconstruction and supervise the mesh extraction using depth, mask images following FlexiCubes~\cite{shenFlexibleIsosurfaceExtraction2023}.
Since we are supervising training using depth $D_\theta, D_\text{gt}$ and mask images $M_\theta, M_\text{gt}$ rendered form the reference objects, we replace the image losses with the ones an $L_2$ loss comparing depth $\mathcal{L}_\text{depth} =\frac{1}{|D_\text{gt}|} \| M_\text{gt} D_\theta - M_\text{gt} D_\text{gt} \|$ and an $L_1$ loss on the rendered mask $\mathcal{L}_M = \frac{1}{|M_\text{gt}|} \| M_\theta - M_\text{gt} \|_1$.
Additionally, the predicted SDF $s_\theta(\xbf)$ is supervised at 1000 randomly sampled points with the ground truth SDF $s_\text{gt}(\xbf)$ every iteration with $\mathcal{L}_\text{sdf} = \frac{1}{N} \sum_{i=1}^N (s_\text{gt}(\xbf_i) - s_\theta(\xbf_i))^2$.
This gives the following loss:
\begin{equation}
      \begin{split}
            \mathcal{L}_\text{mesh} =
            & \lambda_M \mathcal{L}_M +
            \lambda_\text{depth} \mathcal{L}_\text{depth} +
            \lambda_\text{sdf} \mathcal{L}_\text{sdf}  \\
            &\lambda_\text{disp} \mathcal{L}_\text{disp} +
            \lambda_\text{eik} \mathcal{L}_\text{eik} +
            \lambda_\text{op} \mathcal{L}_\text{op}
      \end{split}
\end{equation}
We do not perform second stage optimization in this experiment since we do not reconstruct materials and lighting.

\subsection{Second Stage optimization}

Nvdiffrec supports rendering a transparent Albedo texture $\kd$ during second-stage optimization, where mesh the topology is frozen and only vertex positions, lighting, and materials are optimized.
Allowing for partially transparent materials improves view interpolation quality, especially on scenes with small geometric features, such as \textsc{Ficus}.
Also, since the shading model used in Nvdiffrec does not model refractive surfaces explicitly, these are represented by semi-transparent geometry.

\begin{figure}
      \centering
      \includegraphics[width=\linewidth]{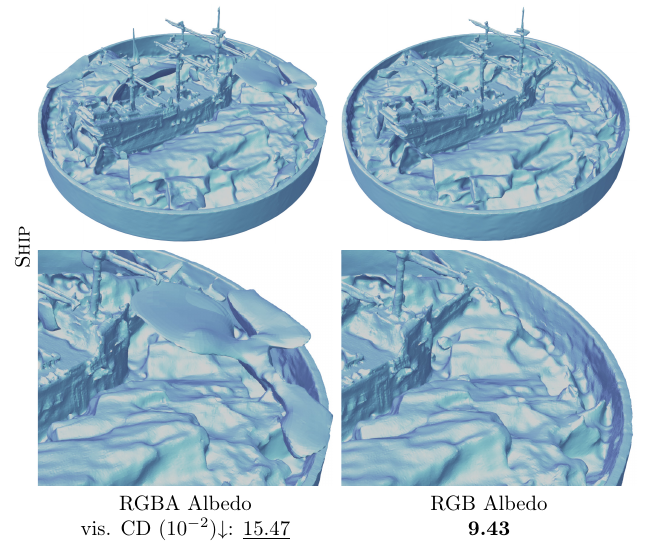}
      \caption{
            Transparency in second stage optimization as proposed by Nvdiffrec.
            Enabling the prediction of transparent Albedo causes the reconstruction to predict transparent blobs (left), decreasing reconstruction accuracy.
      }
      \label{fig:trans}
\end{figure}

\begin{figure*}
      \centering
      \includegraphics[width=\textwidth]{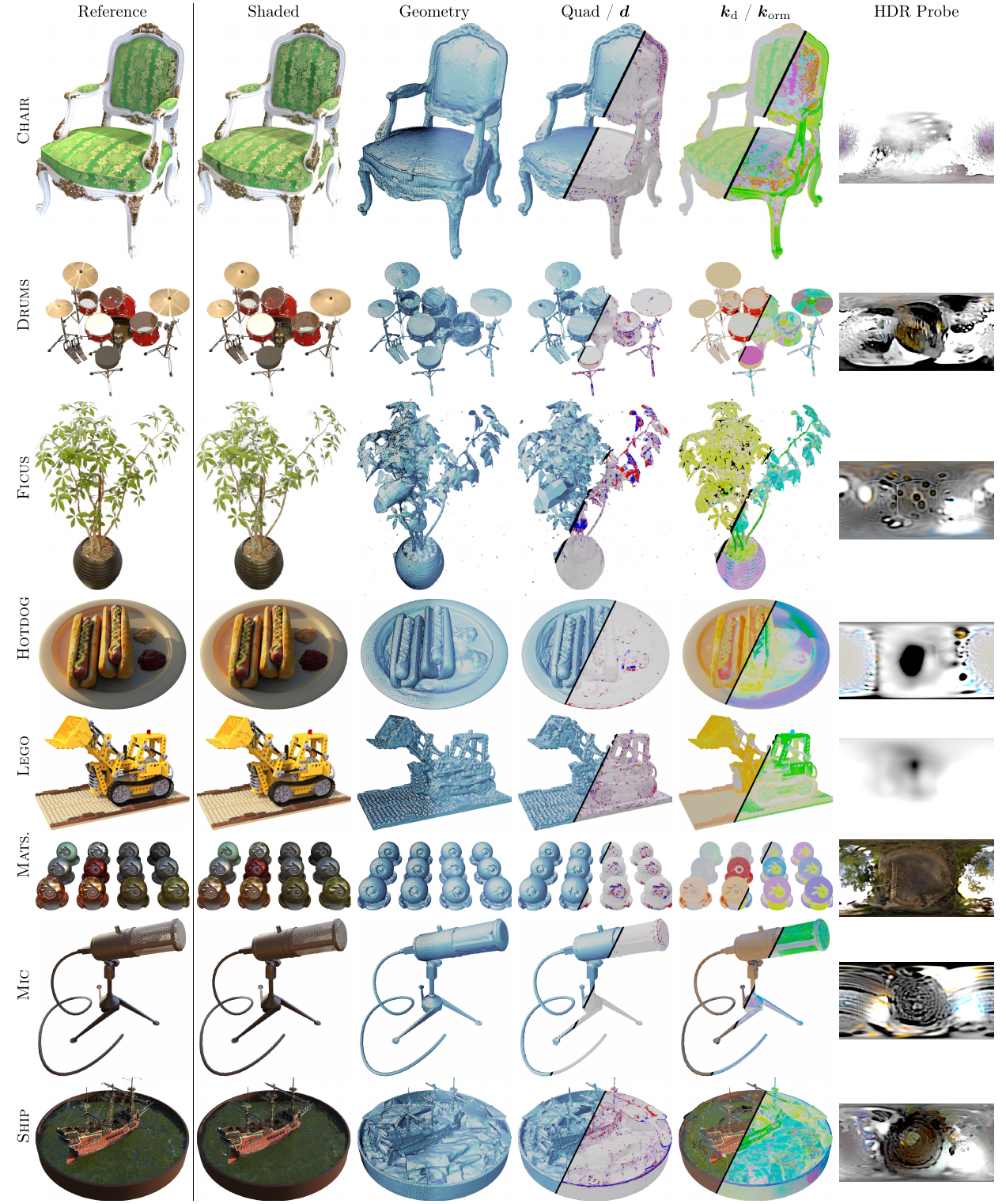}
      \caption{Mesh extraction results on the NeRF Synthetic dataset.
            We show our shaded models, the displaced geometry, quad-dominant meshes with the displacement magnitude, materials, and lighting.
            Quad-dominant meshes capture the base geometry, while high-frequency details are represented by displacement on the subdivided mesh.
            Note: Transparency represents fine structures better in the shaded images.
      }
      \label{fig:nerf_synthetic_qualitative_detials}
\end{figure*}

However, this transparent geometry causes blob-like artifacts, as shown in Fig.~\ref{fig:trans}, which lower chamfer scores.
To give a fair comparison with Nvdiffrec, Nvdiffrecmc, and FlexiCubes, we show results throughout this work using transparency as proposed by Nvdiffrec.
In particular, the results in Fig.~\ref{fig:nerf_synthetic_qualitative_detials} allow using transparent Albedo textures.

\subsection{Differentiable Subdivision Algorithm}
\begin{figure}
      \centering
      \includegraphics[width=\linewidth]{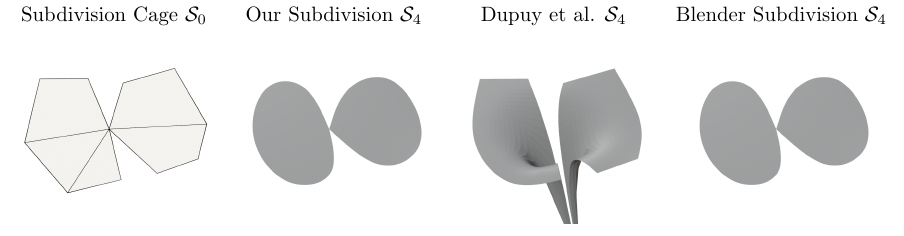}
      \caption{
            The method by Dupuy et al.~\cite{dupuyHalfedgeRefinementRule2021} only subdivides manifold meshes.
            Their method introduces spurious geometry when subdividing non-manifold vertices $\mathcal{S}_0$.
      }
      \label{fig:cc_bow-type}
\end{figure}

The Algorithm proposed by Dupuy et al.~\cite{dupuyHalfedgeRefinementRule2021} as presented only supports manifold meshes.
However, our method can extract non-manifold vertices~\cite{lienhardtTopologicalModelsBoundary1991} during optimization, which must also be subdivided consistently to compute correct gradients on all vertices.
Therefore, we modify the algorithm by Dupuy et al.~\cite{dupuyHalfedgeRefinementRule2021} to freeze non-manifold vertices, shown in Fig.~\ref{fig:cc_bow-type} and in Alg.~\ref{alg:cc-non-manifold-vertex-point}.
We use $\mathcal{S}_d = (\mathcal{H}_d, \mathcal{V}_d)$ to denote the subdivided mesh at the $d$-th level with $\mathcal{H}_d, \mathcal{V}_d$ denoting the half-edges and vertices respectively.

\begin{algorithm}
      \caption{Modified \textsc{VertexPoints} algorithm by ~\cite{dupuyHalfedgeRefinementRule2021} freezing non-manifold vertices.}
      \label{alg:cc-non-manifold-vertex-point}
      \begin{algorithmic}[1]
            \Procedure{NonManifoldVertexPoint}{$\mathcal{S}_d$: Input mesh}

            \State $\mathcal{V}_{d+1} \gets$ \textsc{VertexPoints}($\mathcal{S}_d$)   \Comment{Alg~4~\cite{dupuyHalfedgeRefinementRule2021}}
            \State $n_0, n_1, \dots, n_{|\mathcal{V}_{d+1}|} = 0$
            \State $e_0, e_1, \dots, e_{|\mathcal{V}_{d+1}|} = 0$

            \For {$h \in \mathcal{H}_d$}
            \State $n \gets$ \textsc{Valence}($\mathcal{S}_d, h$)                   \Comment{Alg.~6~\cite{dupuyHalfedgeRefinementRule2021}}
            \State $v \gets$ \textsc{Vert}(h)                                       \Comment{Vertex of $h$}
            \State $n_v \gets n_v + n$                                              \Comment{Valence to vertices}
            \State $e_v \gets e_v + 1$                                              \Comment{Inc.~vertex edges}
            \EndFor

            \For {$v \in \mathcal{V}_{d+1}$}
            \If{$e_v \neq n_v$}
            \State $\mathcal{V}_{d+1}[v] \gets \mathcal{V}_d[v]$                    \Comment{Freeze non-manifold}
            \EndIf
            \EndFor

            \State \Return $\mathcal{V}_{d+1}$
            \EndProcedure
      \end{algorithmic}
\end{algorithm}

\section{Scene Credits}\label{appx:scene-details}

Spot and Bob models (CC-0) by Keenan Kane.
The NeRD dataset~\cite{niemeyerDifferentiableVolumetricRendering2020} (moldGoldCape and ethiopianHead) (CC-NC-SA 4.0).
TanksAndTemple Dataset by Knapitsch et al.~\cite{knapitschTanksTemplesBenchmarking2017}.
We thank the blendswap\footnote{\url{https://blendswap.com/}} users for the models from the NeRF Synthetic dataset~\cite{mildenhallNeRFRepresentingScenes2020a}:
1DInc (chair, CC-0),
bryanajones (drums, CC-BY),
Herberhold (ficus, CC-0),
erickfree (hotdog, CC-0)
Heinzelnisse (lego, CC-BY-NC),
elbrujodelatribu (materials, CC-0),
uped.de (mic, CC-0),
gregzaal (ship, CC-BY-SA).
The environment maps from Poly Heaven (CC0) are shipped with Blender~\cite{communityBlender3DModelling2018}.
Models in the dataset by Mylet et al.~\cite{mylesRobustFieldalignedGlobal2014} are collected from the AIM@Shape database and other popular repositories.

\end{document}